\pdfoutput=1
\documentclass[10pt,journal,compsoc]{IEEEtran}

\ifCLASSOPTIONcompsoc
  \usepackage[nocompress]{cite}
\else
  \usepackage{cite}
\fi

\usepackage{microtype}
\usepackage{amsmath,amssymb,mathtools,amsthm}
\usepackage{graphicx}
\usepackage{booktabs}
\usepackage{multirow}
\usepackage{array}
\usepackage{algorithm}
\usepackage{algorithmic}
\usepackage{stfloats}
\usepackage{placeins}
\usepackage{enumitem}
\usepackage{xcolor}
\usepackage[colorlinks=true,linkcolor=blue!60!black,citecolor=teal!70!black,urlcolor=blue!60!black]{hyperref}
\hypersetup{pdfauthor={Alex Junho Lee},pdftitle={On Approximating Universal Representations with Local Orthogonal Atlases}}

\theoremstyle{plain}
\newtheorem{theorem}{Theorem}
\newtheorem{corollary}{Corollary}
\newtheorem{proposition}{Proposition}

\theoremstyle{definition}
\newtheorem{definition}{Definition}
\newtheorem{remark}{Remark}

\newcommand{\R}{\mathbb{R}}

\newcommand{\SO}{\mathrm{SO}}
\newcommand{\Or}{\mathrm{O}}
\newcommand{\Polar}{\mathrm{Polar}}
\newcommand{\Area}{\mathrm{Area}}
\newcommand{\Xcal}{\mathcal{X}}
\newcommand{\Acal}{\mathcal{A}}
\newcommand{\Bcal}{\mathcal{B}}
\newcommand{\Hcal}{\boldsymbol{H}}
\newcommand{\J}{\boldsymbol{J}}
\newcommand{\para}[1]{\smallskip\noindent\textbf{#1}\ }

\begin{document}

\title{On Approximating Universal Representations with Local Orthogonal Atlases}

\author{Alex~Junho~Lee%
\IEEEcompsocitemizethanks{\IEEEcompsocthanksitem A.~J.~Lee is with the School of Mechanical Systems Engineering, Sookmyung Women's University, Seoul 04310, South Korea (e-mail: alexlee@sookmyung.ac.kr).}}

\markboth{Preprint --- December 2026}%
{Lee: On Approximating Universal Representations with Local Orthogonal Atlases}

\IEEEpubid{\parbox{\textwidth}{\centering\scriptsize Preprint (December 2026). This work has been submitted to the IEEE for possible publication. Copyright may be transferred without notice, after which this version may no longer be accessible.}}

\IEEEtitleabstractindextext{%
\begin{abstract}
Independently trained vision, $3$D, event, and handcrafted encoders often capture compatible semantics of the same physical world, yet aligning their frozen descriptors via one global metric-preserving map routinely fails. We show that across curved manifolds, post-hoc metric alignment is generally local under two obstructions. First, scalar mismatch ($\Delta S{\neq}0$) forbids smooth global state-preserving isometry, while $2$-slice curvature mismatch ($\Delta\kappa{\neq}0$) scales relative-holonomy radius as $|\Delta\kappa|^{-1/2}$. We separate this curvature mismatch from linear stretch via tangent-subspace \emph{Relative Polar Holonomy}. Second, physical observation null-spaces collapse distinct states onto indistinguishable measurements, imposing an encoder-invariant information ceiling. Within these bounds, we construct coordinate-free spherical atlases pairing local rotations (\textsc{Latent-SO}) with a parameter-free polar midpoint (\textsc{Latent-PG}) that preserves non-collapsing null-space conditioning and single-dot-product retrieval. Curvature-guided layer selection, split-conformal sizing, and Sinkhorn-EM bootstrapping further address curved layers, chart budgets, and unpaired scenes. Experiments across analytic manifolds, $11$ foundation models, indoor $6$-DoF ScanNet++, and multi-sensor outdoor and $2$D city-grid benchmarks verify the curvature scaling laws and demonstrate accurate cross-modal retrieval, stable hub inversion, and effective off-route outlier suppression without target coordinates.
\end{abstract}

}

\maketitle
\IEEEdisplaynontitleabstractindextext
\IEEEpeerreviewmaketitle

\section{Introduction}
\label{sec:intro}

\IEEEPARstart{M}{odern} vision and robotics systems rely on heterogeneous frozen encoders, spanning vision foundation models (FMs), $3$D LiDAR, event cameras, and geometric descriptors trained on disjoint objectives. Aligning these representations without retraining enables cross-modal retrieval, database migration, and multi-sensor fusion across mismatched sensors. Relative Representations~\cite{moschella2023relative}, the Platonic Representation Hypothesis (PRH)~\cite{huh2024platonic,ziyin2025proof}, linear-structure alignment~\cite{bangachev2026linear}, and Joint-Embedding Predictive Architecture (JEPA) theory~\cite{balestriero2026jepa} suggest that learned encoders converge toward shared linear, orthogonal, or local relational structure. Empirically, however, global metric compatibility breaks down under calibrated null models~\cite{groger2026aristotelian}, relational-versus-metric tests~\cite{you2026structure}, curvature-matching transfer~\cite{ko2025gear}, modality-gap studies~\cite{yu2026anisoalign,yi2025decipher,mistretta2025cross}, and cross-sensor visual place recognition (VPR)~\cite{lee2026rosetta}.

\begin{figure}[t]
\centering
\includegraphics{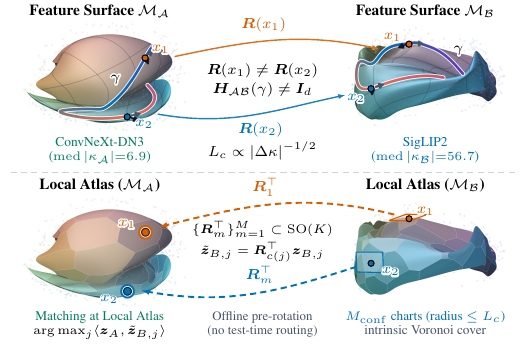}
\caption{\textbf{Top.} Moving a camera along a closed path $\gamma$ ($x_1{\to}x_2{\to}x_1$, Courtyard, $625$ views) maps views onto frozen surfaces $\mathcal{M}_{\Acal}$ (ConvNeXt-DINOv3 [DN3]) and $\mathcal{M}_{\Bcal}$ (SigLIP2) of differing intrinsic curvature, inducing state-dependent alignment ($d$-dimensional tangent loop holonomy $\Hcal_{\Acal\Bcal}(\gamma){\neq}\boldsymbol{I}_d$) and relative coherence radius $L_c^{\mathrm{rel}}{\propto}|\Delta\kappa|^{-1/2}$. \textbf{Bottom.} Keeping both encoders frozen, our coordinate-free calibration fits $M_{\mathrm{conf}}$ conformally sized Voronoi charts (shown as $K$-dimensional rotations $\{\boldsymbol{R}_m\} \subset \SO(K)$, generalized via the polar midpoint \textsc{Latent-PG}) and pre-transforms stored database descriptors offline ($\tilde{\boldsymbol{z}}_{B,j}$) for single inner-product retrieval.}
\label{fig:concept}
\end{figure}

Independently trained encoders map continuous physical scenes onto curved feature surfaces whose local geometries differ, so a single rigid alignment degrades across extended state domains whereas small neighborhoods remain compatible. Just as a spherical surface cannot be mapped onto a single flat chart without metric distortion yet is covered accurately by overlapping local charts, post-hoc universality over smooth $d$-dimensional state manifolds $\Xcal$ ($d \ge 2$) takes the form of a finite Riemannian atlas bounded by two obstructions (Fig.~\ref{fig:concept}, Table~\ref{tab:regimes}). This atlas perspective reconciles high local mutual-$k$-NN agreement in PRH studies~\cite{huh2024platonic} with global metric failure~\cite{groger2026aristotelian,you2026structure}, because each frozen encoder embeds $\Xcal$ onto a unit hypersphere with distinct curvature and stretch that remain locally coherent.

The first obstruction arises from intrinsic surface geometry: bending a flat sheet into a cylinder preserves surface distances, whereas deforming it into a sphere introduces intrinsic curvature that no distance-preserving map can eliminate. Aligning two differently curved encoders at one state therefore leaves a state-dependent rotational drift away from that point. Formally, scalar curvature mismatch ($\Delta S \neq 0$ for $d \ge 2$, reducing to $\Delta\kappa = \kappa_{\Acal} - \kappa_{\Bcal} \neq 0$ on $2$D surfaces) imposes an irreducible geodesic distortion floor on smooth global state-preserving maps. On $2$-slices with $\Delta\kappa \neq 0$, relative-holonomy coherence shrinks as $|\Delta\kappa|^{-1/2}$ while ambient Procrustes coherence scales as $|\Delta\kappa|^{-1/4}$ (Theorem~\ref{thm:curvature}). Only congruent manifolds ($\Delta\kappa{=}0$ with matching intrinsic metrics and extrinsic bending) align via a single rigid rotation.

The second obstruction arises from sensing physics: when an observation channel collapses distinct states onto indistinguishable measurements, such as unlit nighttime imagery, neither a higher-capacity encoder nor a static post-hoc transform can disambiguate them from that channel alone. Separating this \emph{physical observation null-space} from an \emph{encoder modeling deficit} (recoverable by a stronger encoder) clarifies when replacing the encoder suffices and when fusing complementary sensors within a shared hub is physically necessary, as interleaved anchors can obscure local information loss through memorization.

Within these bounds, we partition the feature sphere into Voronoi charts and estimate a closed-form frame per chart. Pure local rotations (\textsc{Latent-SO}) preserve unit conditioning and unseen directions while transposing cleanly, yet leave within-chart anisotropic stretch uncompensated. Unconstrained local ridge-affine regression absorbs that stretch, yet collapses unseen directions toward zero, inflating inverse conditioning by orders of magnitude. Regularizing each local linear map toward its chart rotation preserves isometry along unseen directions, and the polar-geodesic square-root midpoint (\textsc{Latent-PG}, Section~\ref{sec:method_atlas}) balances stretch compensation and stability with no additional tuned hyperparameters. These charts remain nonsingular even when calibration pairs are scarcer than feature dimensions, preserve offline target pre-transformation for single-inner-product retrieval, anchor encoders to a shared hub in linear complexity, and extend to smoothly varying handcrafted descriptors (Corollary~\ref{cor:universal}).

Throughout this work, we address post-hoc metric alignment over compact smooth manifolds $\Xcal$ without external target coordinates, explicitly separating within-environment calibration from cross-environment transfer (Table~\ref{tab:contract}). A calibrated atlas captures the curved manifold of one scene and adapts to unseen scenes via target-domain bootstrapping (Algorithm~\ref{alg:fgw}), whereas discrete taxonomies, combinatorial graphs, and $1$D token streams lie outside this smooth-manifold regime. Although our real-world benchmarks use multi-view grids, handheld $6$-DoF rooms, and multi-sensor loops to evaluate ground-truth geometry, both the theory and coordinate-free atlases operate solely on unit feature spheres $\mathbb{S}^{K-1}$.

\begin{table}[t]
\caption{Geometric Alignment Regimes Matching Fig.~\ref{fig:regimes_3d}(a)--(d)}
\label{tab:regimes}
\centering
\footnotesize
\setlength{\tabcolsep}{1.0pt}
\renewcommand{\arraystretch}{1.02}
\begin{tabular*}{\columnwidth}{@{\extracolsep{\fill}}lcccc@{}}
\toprule
\textsc{Regime} & \textsc{Manifold} & \textsc{Glob.\ SO} & \textsc{Glob.\ Map} & \textsc{Atlas} \\
\midrule
1. Congruent & $\Delta\kappa{=}0$, matched & Exact & Isometric & Exact ($1$ chart) \\
2. Stretch & $\Delta\kappa{=}0$, uniform & Fails & Affine & $\epsilon$-exact (\textsc{PG}) \\
3. Bending & $\Delta\kappa{=}0$, extrinsic & Fails & Isometric & $\epsilon$-exact \\
4. Curvature & $\Delta\kappa{\neq}0$, intrinsic & Fails & Distorts$^*$ & \textbf{$\epsilon$-exact}$^*$ \\
5. Null-space & Physical info loss & Fails & Memorizes & Fano floor$^\dagger$ \\
\bottomrule
\end{tabular*}
\\[2pt]
\raggedright\scriptsize $^*$By Theorem~\ref{thm:curvature}, any smooth global state-preserving map incurs an irreducible geodesic distortion floor, whereas local rotations restore within-chart isometry up to target tolerance $\epsilon > 0$ and \textsc{Latent-PG} absorbs linear stretch at low conditioning. $^\dagger$Static single-channel maps incur a Fano error floor (Theorem~\ref{thm:nullspace}), which multi-sensor hub fusion overcomes.
\end{table}

\subsection{Contributions}
Our main contributions over smooth manifolds are fourfold (with proofs and extended audits in the Supplementary Material):
\begin{enumerate}[leftmargin=1.3em,topsep=1pt,itemsep=1pt]
    \item \emph{Two-obstruction theory (Section~\ref{sec:theory}).} We establish unconditional $d \ge 2$ curvature distortion and $2$D coherence-radius laws (Theorem~\ref{thm:curvature}), $O(N_{\mathrm{enc}})$ hub approximation (Corollary~\ref{cor:universal}), physical null-space ceilings (Theorem~\ref{thm:nullspace}), and boundary-cropped Relative Polar Holonomy (Definition~\ref{def:holonomy}, Proposition~\ref{prop:holonomy}).
    \item \emph{Unified invertible atlases (Section~\ref{sec:method}).} We combine shrinkage-regularized rotations (\textsc{Latent-SO}) with the parameter-free polar-geodesic midpoint (\textsc{Latent-PG}, Proposition~\ref{prop:polargeo}, Algorithm~\ref{alg:atlas}), proving null-space isometry and orientation-preserving invertibility even when calibration pairs are scarcer than feature dimensions. We pair these charts with layer selection, simultaneous split-conformal chart sizing (Theorem~\ref{thm:conformal}), Fused Gromov--Wasserstein (FGW) and Sinkhorn-EM bootstrapping (Algorithm~\ref{alg:fgw}), and sharpness-weighted hub fusion.
    \item \emph{Analytic, foundation-model, and multi-sensor validation (Sections~\ref{sec:exp_analytic}--\ref{sec:exp_nullspace}).} Across analytic manifolds, $11$ frozen vision FMs, ScanNet++, ViViD++, HeLiPR, KITTI-360, $2$D public street-view city grids, and handcrafted descriptors, we verify curvature scaling, intermediate-layer selection, conformal sizing, unpaired bootstrapping, $O(N_{\mathrm{enc}})$ hub closure, and modeling versus photon-starvation regimes.
    \item \emph{Conditioning, inversion, and city-grid null-space audits (Section~\ref{sec:exp_ablations}).} Empirically confirming Proposition~\ref{prop:polargeo}, \textsc{Latent-PG} outperforms \textsc{Latent-SO} under matched bandwidths across all evaluated routes, matches zero-prior Local Affine outdoors at two to three orders of magnitude lower $\mathrm{cond}$, Pareto-dominates forward and inverse hub retrieval, and reduces off-route $2$D city-grid misassignments by factors of $5\text{--}8$.
\end{enumerate}

\section{Related Work}
\label{sec:related}

Post-hoc alignment of frozen representations spans global similarity, intra-encoder geometry, and local transport or calibration. We group prior methods by their geometric assumptions.

\subsection{Global Alignment and Modality Gaps}
Classical similarity indices, including SVCCA~\cite{raghu2017svcca}, PWCCA~\cite{morcos2018pwcca}, and CKA~\cite{kornblith2019cka}, measure global linear or kernel correlation across networks. Extending these diagnostics to explicit alignment, Relative Representations~\cite{moschella2023relative}, the Platonic Representation Hypothesis (PRH)~\cite{huh2024platonic,ziyin2025proof}, linear-structure theory~\cite{bangachev2026linear}, and JEPA analyses~\cite{balestriero2026jepa,balestriero2026reasoning} study when models align via a global orthogonal or linear map, with~\cite{balestriero2026reasoning} training a target JEPA through view search toward the linear ceiling of a frozen anchor. Latent Functional Maps~\cite{fumero2024latent} lift shape functional maps~\cite{ovsjanikov2012functional} to learned latents via Laplace--Beltrami eigenbases, while Canonical Correlation Analysis (CCA)~\cite{hotelling1936cca} removes linear anisotropy. Without parallel pairs, iterative Procrustes with CSLS~\cite{conneau2018word}, Gromov--Wasserstein transport~\cite{alvarezmelis2018gromov}, Wasserstein--Procrustes~\cite{grave2019wasserstein}, blind QAP matching~\cite{schnaus2025blind}, and GeoWarP~\cite{schnaus2026geowarp} fit global distribution maps.

Global alignment and whitening remain limited to one map and cannot eliminate second-order curvature mismatch (Theorem~\ref{thm:curvature}) or pre-extraction physical signal loss (Theorem~\ref{thm:nullspace}). Recent empirical studies confirm that global metric compatibility deteriorates under calibrated null models~\cite{groger2026aristotelian} and relational-versus-metric tests~\cite{you2026structure}. Modality-gap analyses trace part of this error to dimension collapse into distinct hyperplanes~\cite{yi2025decipher}, shared versus unique information~\cite{tjandrasuwita2025emergence}, intra-modal CLIP distortion~\cite{mistretta2025cross}, and first-order anisotropy reduced by post-hoc standardization ($\mathrm{I0T}_{\mathrm{post}}$~\cite{an2025i0t}) or bounded anisotropic correction (AnisoAlign~\cite{yu2026anisoalign}), yet none handle curved geometry.

\subsection{Latent Manifold Geometry and Spectral Collapse}
First-order spectral metrics capture single-encoder collapse, including dimensional collapse~\cite{jing2022dimensional}, RankMe~\cite{garrido2023rankme}, $\alpha$-ReQ~\cite{agrawal2022alphareq}, hyperspherical uniformity~\cite{wang2020hypersphere}, neural collapse~\cite{yaras2022neural}, and the cone effect~\cite{liang2022modalitygap}, yet miss relative curvature and state-fiber collapse.

Classical Riemannian geometry characterizes curvature and geodesic balls~\cite{docarmo1992riemannian,gray1974volume}, reconstructs single-space embeddings~\cite{zhang2004principal,singer2012vector}, defines intrinsic means~\cite{pennec2006intrinsic}, or optimizes on Stiefel, Grassmann, and SPD matrix manifolds~\cite{edelman1998geometry,absil2008optimization,turaga2011statistical,harandi2018dimensionality,chakraborty2022manifoldnet}. Unlike trainable Ricci-curvature matching (GEAR~\cite{ko2025gear}) or single-encoder metric and whitened-holonomy probes~\cite{arvanitidis2018oddity,shao2018riemannian,sevetlidis2026holonomy}, we operate post-hoc on unwhitened frozen features, show that relative curvature vanishes under congruence, and measure relative curvature flux on the tangent subspace.

\subsection{Local Alignment, Optimal Transport, and Conformal Prediction}
Classical domain adaptation aligns global distributions via Grassmann flow~\cite{gong2012gfk}, subspace alignment~\cite{fernando2013subspace}, or optimal transport~\cite{courty2017optimal,peyre2019computational}. For unpaired alignment, Syrota et al.~\cite{syrota2026identifiable} pull back a shared ambient data metric to achieve Gromov--Wasserstein identifiability, whereas heterogeneous sensors and handcrafted descriptors lack both a common input metric and input-space Jacobians. Across continuous manifolds spanned by geometric descriptors, place-recognition backbones~\cite{arandjelovic2018netvlad}, and vision foundation models (Section~\ref{sec:exp_setup}), global maps fail as relative curvature accumulates.

Unlike concurrent \textsc{Rosetta}~\cite{lee2026rosetta}, which runs online spatial-prior Soft EM and RANSAC for cross-modal VPR, we prove the two-obstruction theory and build offline coordinate-free Voronoi charts along an invertible polar geodesic (versus \textsc{Coord-SO (Oracle)}). We also introduce canonical-hub fusion, unpaired Sinkhorn-OT and FGW bootstrapping~\cite{memoli2011gromov,cuturi2013sinkhorn,vayer2019fused,peyre2019computational}, handcrafted-to-FM alignment across four benchmarks~\cite{yeshwanth2023scannetpp,lee2022vivid,jung2024helipr,liao2023kitti360}, and split-conformal sizing~\cite{vovk2005algorithmic,tibshirani2019conformal,angelopoulos2023conformal}.

\section{Geometry of Post-Hoc Representation Alignment}
\label{sec:theory}

We organize the geometric limits of post-hoc alignment around three principles and establish a formal guarantee for each. First, two feature manifolds admit a smooth global state-preserving isometry only when their intrinsic curvatures match, whereas curvature discrepancy causes distortion to grow with region size while small neighborhoods still admit accurate piecewise-orthogonal maps (\textbf{C1}, Theorem~\ref{thm:curvature}, Corollary~\ref{cor:universal}). Second, when physical sensing erases the difference between distinct locations, no post-hoc transform can recover lost mutual information (\textbf{C2}, Theorem~\ref{thm:nullspace}). Third, measuring path-order rotation mismatch across local surface tangent cells separates curvature discrepancy from linear stretch while avoiding flat ambient cancellation in $O(N_{\mathrm{enc}})$ passes (\textbf{C3}, Definition~\ref{def:holonomy}, Proposition~\ref{prop:holonomy}).

\begin{figure*}[t]
\centering
\includegraphics{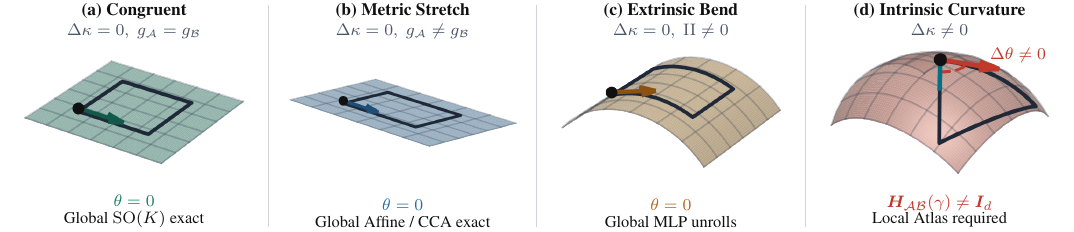}
\caption{Four geometric regimes separating first-order metric mismatch, extrinsic bending, and second-order intrinsic curvature discrepancy over a $2$D state patch. \textbf{(a)} Congruent manifolds ($\Delta\kappa{=}0$, matching local metric $g$ and extrinsic bending) align via one rigid rotation ($M{=}1$). \textbf{(b)} Spatially uniform anisotropic stretch ($\Delta\kappa{=}0$, constant $g_{\Acal}{\neq}g_{\Bcal}$) breaks orthogonality yet remains intrinsically flat, admitting an exact global affine or whitening map. \textbf{(c)} Developable bending ($\Delta\kappa{=}0, \mathrm{II}{\neq}0$) curves extrinsically in ambient space yet unrolls isometrically via a smooth nonlinear map. \textbf{(d)} Intrinsic curvature mismatch ($\Delta\kappa{\neq}0$) induces path-dependent holonomy ($\Hcal_{\Acal\Bcal}(\gamma){\neq}\boldsymbol{I}_d$, loop angle $\Delta\theta{\neq}0$) and an irreducible global geodesic distortion floor, requiring a local chart atlas.}
\label{fig:regimes_3d}
\end{figure*}

\subsection{Induced Geometry of Frozen Encoders}
Not every geometric deformation precludes global alignment (Fig.~\ref{fig:regimes_3d}). Under matching local shapes (congruent geometry), one global rotation suffices ($M{=}1$). On intrinsically flat patches, one global affine map removes uniform axis stretch, and bending a flat plane into a cylinder (extrinsic bending) develops isometrically without metric distortion. Only \emph{intrinsic curvature mismatch} warps surface distances nonlinearly, causing location-dependent rotational drift requiring local charts.

To make these four regimes precise, let $\Xcal$ be a compact connected $d$-dimensional smooth Riemannian state manifold ($d \ge 2$) with intrinsic metric $d_{\Xcal}$. Calibration-fitted top-$K$ PCA and $\ell_2$-normalization map frozen encoders to smooth injective embeddings $\phi_{\Acal}, \phi_{\Bcal} : \Xcal \to \mathbb{S}^{K-1}$ ($K \ge d+2$). Ambient spherical isometries between $\mathcal{M}_{\Acal} := \phi_{\Acal}(\Xcal)$ and $\mathcal{M}_{\Bcal} := \phi_{\Bcal}(\Xcal)$ lie in $\Or(K)$, reducing to $\SO(K)$ when orientations match. For thin SVD $\boldsymbol{A} = \boldsymbol{U}\boldsymbol{\Sigma}\boldsymbol{V}^\top \in \R^{m \times n}$ ($m \ge n$), we write $\Polar(\boldsymbol{A}) := \boldsymbol{U}\boldsymbol{V}^\top$ for its closest column-orthonormal factor, and for square $\boldsymbol{A} \in \R^{K \times K}$ we denote its orientation-preserving rotation projection ($\det{=}+1$) by $\Polar_{\SO}(\boldsymbol{A}) \in \SO(K)$~\cite{umeyama1991least} (Supplementary Section~S1.6). Assuming $C^3$-smoothness (or $C^2$ via the Gauss equation) induces pullback metrics~\cite{arvanitidis2018oddity,shao2018riemannian} $g_{\Acal} = \J_{\Acal}^\top \J_{\Acal}$ and $g_{\Bcal} = \J_{\Bcal}^\top \J_{\Bcal}$ ($\J_{\Acal} = \mathrm{d}\phi_{\Acal}$, capturing local tangent stretch), the second fundamental form $\mathrm{II}$ (capturing extrinsic bending), intrinsic distances $d_{\Acal}$ and $d_{\Bcal}$, sectional curvatures $\kappa_{\Acal}(x,\Pi)$ and $\kappa_{\Bcal}(x,\Pi)$ on $2$-planes $\Pi \subset T_x\Xcal$, and scalar curvatures $S_{\Acal}(x)$ and $S_{\Bcal}(x)$ (capturing intrinsic curvature). We define \emph{relative sectional curvature} and \emph{relative scalar curvature} as
\begin{equation}
\label{eq:rel_curv}
\begin{aligned}
    \Delta\kappa(x,\Pi) &:= \kappa_{\Acal}(x,\Pi) - \kappa_{\Bcal}(x,\Pi), \\
    \Delta S(x) &:= S_{\Acal}(x) - S_{\Bcal}(x).
\end{aligned}
\end{equation}
While $\ell_2$-normalization fixes unit ambient radius on $\mathbb{S}^{K-1}$, local tangent magnification on $\Pi$ rescales raw curvature inversely with $2$-plane area ratio $\alpha_\Pi := \sqrt{\det(g_{\Acal}|_\Pi^{-1}g_{\Bcal}|_\Pi)}$, motivating the scale-invariant flux $\kappa_{\Acal} - \alpha_\Pi\kappa_{\Bcal}$ in Corollary~\ref{cor:universal} and Proposition~\ref{prop:holonomy}.

\subsection{Curvature Mismatch and Local Coherence}
Two facts follow directly from curved surface geometry. First, positively curved spheres enclose less area per geodesic radius than flat space whereas negatively curved saddles enclose more, so any curvature mismatch ($\Delta S \neq 0$ or $\Delta\kappa \neq 0$) creates a quadratic distance-distortion floor. Second, rotational drift across a $2$D surface patch grows with enclosed curvature times area, limiting relative coherence radius as $|\Delta\kappa|^{-1/2}$, whereas ambient chord-versus-arc sag scales with normal bending and yields a milder ambient scale $|\Delta\kappa|^{-1/4}$. We formalize these laws in Theorem~\ref{thm:curvature} using Gray's volume expansion~\cite{gray1974volume}, Gauss--Bonnet geometry~\cite{docarmo1992riemannian}, and the spherical Gauss equation (proof in Supplementary Section~S1.1).

\begin{theorem}[Curvature Distortion and Local Coherence Scales]
\label{thm:curvature}
Suppose $\phi_{\Acal},\phi_{\Bcal}$ are $C^5$-smooth embeddings over a compact smooth $d$-manifold $\Xcal$ ($d \ge 2$). Over a $g_{\Acal}$-geodesic ball $\Omega_R \subset \Xcal$ of radius $R$ centered at $x_0$ (below the injectivity radii of $g_{\Acal}$ and $g_{\Bcal}$ at $x_0$), define the geodesic bi-Lipschitz distortion of $\Phi := \phi_{\Bcal}\circ\phi_{\Acal}^{-1}$ on $\phi_{\Acal}(\Omega_R)$ by
\begin{equation}
\label{eq:distortion}
    D(\Phi|_{\phi_{\Acal}(\Omega_R)}) := \sup_{x \neq y \in \Omega_R} \max\!\left\{\frac{d_{\Bcal}(x,y)}{d_{\Acal}(x,y)},\,\frac{d_{\Acal}(x,y)}{d_{\Bcal}(x,y)}\right\}.
\end{equation}
\begin{enumerate}[leftmargin=1.3em,topsep=1pt,itemsep=1pt]
    \item \emph{Unconditional $d \ge 2$ distortion floor.} If $\Delta S(x_0) \neq 0$, then for sufficiently small $R$ there exists $c_d > 0$ depending only on $d$ such that
    \begin{equation}
    \label{eq:bilipschitz}
        \log D(\Phi|_{\phi_{\Acal}(\Omega_R)}) \;\ge\; c_d\,|\Delta S(x_0)|\,R^2 - O(R^4),
    \end{equation}
    so $\log D(\Phi|_{\phi_{\Acal}(\Omega_R)}) = \Omega(|\Delta S(x_0)|\,R^2)$ as $R \to 0$. For $d{=}2$, $S{=}2\kappa$ and $\Area_{\Acal}(\Omega_R){=}\pi R^2 + O(R^4)$, giving $\log D(\Phi|_{\phi_{\Acal}(\Omega_R)}) = \Omega(|\Delta\kappa(x_0)|\,\Area_{\Acal}(\Omega_R))$.
    \item \emph{Local coherence scales on $2$-slices.} On a smooth $2$-slice $\Sigma \subset \Xcal$ at $x_0$ with intrinsic Gaussian curvature mismatch $\Delta\kappa_\Sigma(x_0) := K_{\Sigma,\Acal}(x_0) - K_{\Sigma,\Bcal}(x_0) \neq 0$ and matched local metrics $g_{\Acal}|_\Sigma(x_0){=}g_{\Bcal}|_\Sigma(x_0)$, let $L_c^{\mathrm{rel}}(\epsilon)$ be the largest $g_{\Acal}|_\Sigma$-radius $r$ keeping Gauss--Bonnet relative loop holonomy $\le \epsilon > 0$ for all $r' \le r$. Comparing $\phi_{\Bcal}$ against a flat Euclidean ($\mathrm{II}_{\Acal}{=}0$ in $\R^K$) or great-sphere ($\mathrm{II}_{\Acal}^{\mathbb{S}^{K-1}}{=}0$ in $\mathbb{S}^{K-1}$) reference $\phi_{\Acal}$ aligned at $x_0$ ($\phi_{\Acal}(x_0){=}\phi_{\Bcal}(x_0)$, $\mathrm{d}\phi_{\Acal}(x_0)|_\Sigma{=}\mathrm{d}\phi_{\Bcal}(x_0)|_\Sigma$, $\Gamma_{\Acal}|_\Sigma(x_0){=}\Gamma_{\Bcal}|_\Sigma(x_0)$) with $\|\mathrm{II}_{\Bcal}\|^2 \le C|\Delta\kappa_\Sigma|$ (or $\|\mathrm{II}_{\Bcal}^{\mathbb{S}^{K-1}}\|^2 \le C|\Delta\kappa_\Sigma|$), let $L_c^{\mathrm{abs}}(\epsilon)$ be the largest radius $r$ keeping uncentered linear $\SO(K)$ ambient RMS Procrustes error $\le \epsilon$ for all $r' \le r$ (proof in Supplementary Section~S1.1). For any compact range $0 < \kappa_{\min} \le |\Delta\kappa_\Sigma| \le \kappa_{\max}$ (bounded derivatives) as $\epsilon \to 0^+$ below injectivity radius,
    \begin{equation}
    \label{eq:coherence_scale}
    \begin{aligned}
        L_c^{\mathrm{rel}}(\epsilon) &= \Theta\!\left(\epsilon^{1/2}|\Delta\kappa_\Sigma|^{-1/2}\right), \\
        L_c^{\mathrm{abs}}(\epsilon) &= \Theta\!\left(\epsilon^{1/2}|\Delta\kappa_\Sigma|^{-1/4}\right).
    \end{aligned}
    \end{equation}
\end{enumerate}
\end{theorem}

\para{Scope of Theorem~\ref{thm:curvature}.}
Under Theorem~\ref{thm:curvature}, geodesic metric preservation fails globally, whereas pointwise ambient interpolation can still exist on simple analytic surfaces. For example, mapping a flat Clifford torus patch $\frac{1}{\sqrt{2}}(\cos u,\sin u,\cos v,\sin v) \subset \mathbb{S}^3$ ($\kappa_{\Acal}{\equiv}0$) to a great $2$-sphere patch $(\cos u\cos v,\sin u\cos v,\sin v,0)$ ($\kappa_{\Bcal}{\equiv}+1$, $\Delta\kappa{\equiv}-1$) admits the exact degree-$2$ map $\Phi(z) = (2z_1z_3, 2z_2z_3, \sqrt{2}z_4, 0)$ with zero pointwise error, yet it still satisfies~\eqref{eq:bilipschitz}. Theorem~\ref{thm:curvature} thus separates pointwise interpolation from global metric preservation, explaining why unconstrained adapters warp curved patches and degrade out-of-distribution (OOD) retrieval on vision FMs.

Even when global maps fail ($\Delta\kappa \neq 0$), partitioning $\Xcal$ inside the coherence radius renders each patch nearly congruent to a reference hub $\phi^*$, so per-patch rotations restore local accuracy and connect all $\binom{N_{\mathrm{enc}}}{2}$ pairs transitively via $N_{\mathrm{enc}}{-}1$ hub atlases.

\begin{corollary}[Piecewise-Orthogonal Approximation and $O(N_{\mathrm{enc}})$ Hub Closure]
\label{cor:universal}
Let $\{\phi^{(k)} : \Xcal \to \mathbb{S}^{K-1}\}_{k=1}^{N_{\mathrm{enc}}}$ be $C^2$-smooth embeddings ($C^3$ for curvature flux) of compact $\Xcal$ ($K \ge d+2$) against a designated reference hub $\phi^* \in \{\phi^{(k)}\}_{k=1}^{N_{\mathrm{enc}}}$ ($\mathcal{M}^* := \phi^*(\Xcal)$, $\boldsymbol{z}^*(x) := \phi^*(x)$). As target tolerance $\epsilon_k \to 0^+$ (proof and operator-norm definitions in Supplementary Section~S1.2):
\begin{enumerate}[leftmargin=1.3em,topsep=1pt,itemsep=1pt]
    \item \emph{Local chart budget.} Each $\phi^{(k)}$ approximates $\mathcal{M}^*$ within ambient error $\|\boldsymbol{R}_{c_k(x)}^{(k)\top}\phi^{(k)}(x){-}\boldsymbol{z}^*(x)\|_2 \le \epsilon_k$ using $M_k$ local rotations in $\SO(K)$ with chart index $c_k(x) \in \{1,\dots,M_k\}$. Under uncompensated tangent stretch (bound $L_1^{(k)} > 0$), chart count scales as $M_k = O(\mathrm{Vol}_{g^*}(\Xcal)(L_1^{(k)}/\epsilon_k)^d)$. Once local metrics match everywhere ($g^{(k)} \equiv g^*$ with bending bound $\bar{L}_2^{(k)} > 0$), this rate improves to $M_k = O(\mathrm{Vol}_{g^*}(\Xcal)(\bar{L}_2^{(k)}/\epsilon_k)^{d/2})$. Independently, on $d{=}2$ (without requiring $g^{(k)} \equiv g^*$), bounding per-chart relative holonomy flux (bound $\bar{\kappa}_k > 0$) requires $M_k = O(\mathrm{Vol}_{g^*}(\Xcal)\bar{\kappa}_k/\epsilon_k)$ charts. Whenever the inverse embedding is globally bi-Lipschitz on $\mathcal{M}^*$ or $\mathcal{M}^{(k)}$, restricted spherical Voronoi cells induced by an ambient $\Theta(r_k)$-covering in $\mathbb{S}^{K-1}$ inherit these rates.
    \item \emph{$O(N_{\mathrm{enc}})$ hub transitivity and fusion.} Calibrating $N_{\mathrm{enc}}{-}1$ hub atlases induces direct-pair-free maps $\boldsymbol{R}_{c_b(x)}^{(b)}\boldsymbol{R}_{c_a(x)}^{(a)\top} \in \SO(K)$ across all $\binom{N_{\mathrm{enc}}}{2}$ pairs with additive error
    \begin{equation}
    \label{eq:transitive_bound}
        \bigl\|\boldsymbol{R}_{c_b(x)}^{(b)}\boldsymbol{R}_{c_a(x)}^{(a)\top}\phi^{(a)}(x) - \phi^{(b)}(x)\bigr\|_2 \;\le\; \epsilon_a + \epsilon_b,
    \end{equation}
    and provides non-degenerate spherical fusion $\tilde{\boldsymbol{z}}_{\mathrm{fuse}}(x) \propto \sum_k w_k \boldsymbol{R}_{c_k(x)}^{(k)\top}\phi^{(k)}(x)$ ($w_k \ge 0, \sum_k w_k > 0$) whenever $\epsilon_k < \sqrt{2}$.
\end{enumerate}
\end{corollary}

Corollary~\ref{cor:universal}(1) shows why pure rotations (\textsc{Latent-SO}) suffer $O(\epsilon^{-d})$ growth under tangent stretch ($L_1^{(k)} > 0$) whereas full local metric matching reduces that exponent to $O(\epsilon^{-d/2})$, motivating polar-geodesic stretch compensation (\textsc{Latent-PG}, Section~\ref{sec:method_atlas}) at finite $M$. Smoothly varying handcrafted descriptors (Scan Context, HOG) share this local continuity, whereas eigenvector sign flips in M2DP introduce local discontinuities.

\subsection{Observation Null-Spaces and Information Limits}
Geometric patching resolves alignment mismatch, yet cannot recover information lost during sensing. When distinct states yield nearly indistinguishable observations (such as unlit nighttime imagery), retrieval fails for any encoder (\emph{physical null-space}), whereas an \emph{encoder modeling deficit} discards invariances preserved in the raw signal. Applying the Data Processing and Fano inequalities~\cite{cover2006elements} along $U \to \mathcal{O}_{\Acal} \to Z_{\Acal} := f_{\Acal}(\mathcal{O}_{\Acal})$ ($\phi_{\Acal} = f_{\Acal}\circ\mathcal{O}_{\Acal}$) bounds every static post-hoc map $\Phi$ (Theorem~\ref{thm:nullspace}).

\begin{theorem}[Observation Null-Space Error Floor]
\label{thm:nullspace}
Let $\mathcal{C}_{2\delta} \subset \Xcal$ be a maximum-cardinality strict $2\delta$-packing ($\delta > 0$) of compact $\Xcal$ ($|\mathcal{C}_{2\delta}| \ge 2$), $U \in \mathcal{C}_{2\delta}$ a discrete state hypothesis, $\phi_{\Bcal}$ injective on $\mathcal{C}_{2\delta}$ ($Z_{\Bcal} := \phi_{\Bcal}(U)$), and $Z_{\Acal} := f_{\Acal}(\mathcal{O}_{\Acal})$ with $\mathcal{O}_{\Acal} \sim P(\mathcal{O}_{\Acal}\mid U)$. For every pointwise map $\Phi : \R^K \to \R^K$ and decoder $\hat{x} : \R^K \to \Xcal$,
\begin{equation}
\label{eq:fano_bound}
\begin{aligned}
    \mathbb{P}\!\left(d_{\Xcal}(\hat{x}(\Phi(Z_{\Acal})), U) > \delta\right)
    &\;\ge\; \frac{H(U \mid Z_{\Acal}) - 1}{\log_2 |\mathcal{C}_{2\delta}|} \\
    &\;\ge\; \frac{H(U) - I(U; \mathcal{O}_{\Acal}) - 1}{\log_2 |\mathcal{C}_{2\delta}|},
\end{aligned}
\end{equation}
where $I(Z_{\Acal}; Z_{\Bcal}) = I(U; Z_{\Acal}) \le I(U; \mathcal{O}_{\Acal})$ regardless of nuisance-inflated marginal entropy $H(Z_{\Acal})$ (proof in Supplementary Section~S1.3).
\end{theorem}

\begin{remark}[Local Memorization Under Calibration Overlap]
\label{rem:memorization}
When calibration anchors lie within the spatial correlation range of test queries on $\Xcal$, repeating within-channel cues (such as fixed streetlights) allow expressive adapters to act as local lookup tables, masking physical information loss until audited on spatially disjoint regions across encoder invariance tiers.
\end{remark}

\subsection{Measuring Curvature via Relative Polar Holonomy}
Propagating local tangent orientation across a grid cell from one vertex to its diagonal neighbor along opposite two-edge paths (horizontally then vertically versus vertically then horizontally) yields identical frames on an intrinsically flat sheet or developable cylinder, whereas on a curved surface the resulting frames differ by a rotation proportional to cell area times Gaussian curvature. Equivalently, transporting a frame forward along one two-edge path and returning along the other around cell boundary $\gamma = \partial c$ isolates this path-order holonomy while remaining invariant to global rotation and uniform scaling.

\begin{figure}[t]
\centering
\includegraphics{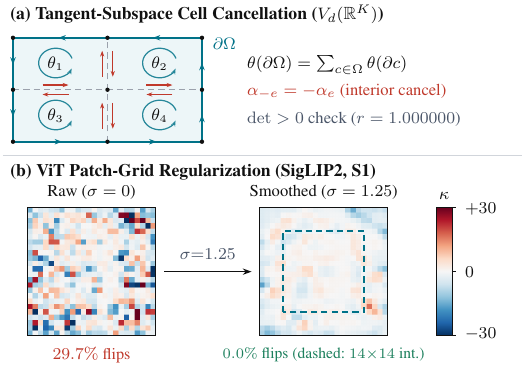}
\caption{Curvature estimation via tangent-subspace holonomy. \textbf{(a)} Restricting parallel transport to $V_d(\R^K)$ avoids full-rank telescoping~\eqref{eq:telescoping}, while shared-edge cancellation provides an exact orientation check (boundary-vs.-cell Stokes correlation $r{=}1.000000$). \textbf{(b)} Patch-tokenized ViT field (SigLIP2-SO400M, Courtyard S1): raw differences ($\sigma{=}0$) cause $29.7\%$ reflection flips, whereas truncated Gaussian smoothing ($\sigma{=}1.25$) with $m{=}4$ cropping (dashed teal box, $14{\times}14$ interior cells) eliminates both flips and border-padding bias.}
\label{fig:holonomy_aliasing}
\end{figure}

Inside an ambient embedding space $\R^K$, however, chaining full-rank local alignment rotations $\boldsymbol{R}(x_t) \in \SO(K)$ around any closed boundary $\gamma = (x_0,\dots,x_T{=}x_0)$ cancels identically,
\begin{equation}
\label{eq:telescoping}
    \prod_{t=0}^{T-1} \boldsymbol{R}(x_t)^\top \boldsymbol{R}(x_{t+1}) \;=\; \boldsymbol{R}(x_0)^\top \boldsymbol{R}(x_T) \;=\; \boldsymbol{I}_K,
\end{equation}
because $\R^K$ itself is flat. Extending single-model holonomy~\cite{sevetlidis2026holonomy}, we restrict steps to the $d$-dimensional tangent subspace of each surface on the Stiefel manifold $V_d(\R^K) := \{\boldsymbol{V} \in \R^{K \times d} : \boldsymbol{V}^\top \boldsymbol{V} = \boldsymbol{I}_d\}$~\cite{edelman1998geometry,absil2008optimization,turaga2011statistical} (Fig.~\ref{fig:holonomy_aliasing}a). Forming orthonormal tangent bases $\boldsymbol{V}_d(x) = \Polar(\J_{\Acal}(x))$ and $\boldsymbol{U}_d(x) = \Polar(\J_{\Bcal}(x))$ yields the Relative Polar Holonomy $\Hcal_{\Acal\Bcal}$ (Definition~\ref{def:holonomy}), isolating relative curvature flux (Proposition~\ref{prop:holonomy}).

\begin{definition}[Relative Polar Holonomy]
\label{def:holonomy}
Assuming full-rank Jacobians $\J_{\Acal},\J_{\Bcal} \in \R^{K \times d}$ and nonsingular step overlaps along $\gamma = (x_0,\dots,x_T{=}x_0)$, let $\boldsymbol{G}_{\Acal}(x_0) = \boldsymbol{V}_d(x_0)^\top\J_{\Acal}(x_0)$ and $\boldsymbol{G}_{\Bcal}(x_0) = \boldsymbol{U}_d(x_0)^\top\J_{\Bcal}(x_0)$ denote local coordinate-gauge factors. Define discrete parallel transport $\boldsymbol{T}_{\Acal}(\gamma)$ ($\boldsymbol{T}_{\Bcal}(\gamma)$ analogously via $\boldsymbol{U}_d$), basepoint alignment $\boldsymbol{P}_d(0)$, and Relative Polar Holonomy $\Hcal_{\Acal\Bcal}(\gamma)$ as
\begin{equation}
\label{eq:holonomy}
\begin{aligned}
    \boldsymbol{T}_{\Acal}(\gamma) &:= \prod_{t=0}^{T-1} \Polar\!\left(\boldsymbol{V}_d(x_t)^\top \boldsymbol{V}_d(x_{t+1})\right), \\
    \boldsymbol{P}_d(0) &:= \Polar\!\left(\boldsymbol{G}_{\Bcal}(x_0)\boldsymbol{G}_{\Acal}(x_0)^{-1}\right) \in \Or(d), \\
    \Hcal_{\Acal\Bcal}(\gamma) &:= \boldsymbol{P}_d(0)^\top \boldsymbol{T}_{\Bcal}(\gamma)^\top \boldsymbol{P}_d(0)\,\boldsymbol{T}_{\Acal}(\gamma) \in \Or(d).
\end{aligned}
\end{equation}
\end{definition}

\begin{proposition}[Gauge Invariance, Flux Factorization, and Linear Cost]
\label{prop:holonomy}
Under the regularity conditions of Definition~\ref{def:holonomy}, denote each step rotation along edge $e=(x_t,x_{t+1})$ by $\boldsymbol{Q}_{e,\Acal} := \Polar(\boldsymbol{V}_d(x_t)^\top \boldsymbol{V}_d(x_{t+1}))$ and $\boldsymbol{Q}_{e,\Bcal} := \Polar(\boldsymbol{U}_d(x_t)^\top \boldsymbol{U}_d(x_{t+1}))$ (full proof in Supplementary Section~S1.4):
\begin{enumerate}[leftmargin=1.3em,topsep=1pt,itemsep=1pt]
    \item \emph{Orthogonal and uniform-scale invariance.} On $\R^K$ ($s{=}1$ on $\mathbb{S}^{K-1}$), $\phi_{\Bcal} = s\,\boldsymbol{R}^*\phi_{\Acal}$ ($\boldsymbol{R}^* \in \Or(K)$, $s > 0$) yields $\Hcal_{\Acal\Bcal}(\gamma) = \boldsymbol{I}_d$ on every loop $\gamma$. For $C^3$ embeddings on $d{=}2$ with area ratio $\alpha_\Pi = \sqrt{\det(g_{\Acal}^{-1}g_{\Bcal})}$, as mesh width $h \to 0$ on a contractible patch $\Omega$ ($\gamma{=}\partial\Omega$), $\Hcal_{\Acal\Bcal}$ measures scale-invariant \emph{area-weighted curvature flux discrepancy} $\int_\Omega(\kappa_{\Acal}\mathrm{d}A_{\Acal} - \kappa_{\Bcal}\mathrm{d}A_{\Bcal}) = \int_\Omega(\kappa_{\Acal} - \alpha_\Pi\kappa_{\Bcal})\mathrm{d}A_{\Acal}$.
    \item \emph{Abelian factorization and algebraic Stokes identity.} For $d{=}2$ with orientation-preserving, non-antipodal steps on both encoders ($\det\boldsymbol{Q}_{e,\Acal}{=}\det\boldsymbol{Q}_{e,\Bcal}{=}+1$, $\boldsymbol{Q}_{e,\Acal},\boldsymbol{Q}_{e,\Bcal} \neq -\boldsymbol{I}_2$) and $\det\boldsymbol{P}_2(0){=}+1$, each step reduces to an unwrapped signed angle $\alpha_e \in (-\pi,\pi)$ and $\theta_{\Acal}(\gamma) := \sum_{e\in\gamma}\alpha_e$, giving a clockwise planar rotation $\Hcal_{\Acal\Bcal}(\gamma) = \boldsymbol{R}_2(\theta_{\Acal}(\gamma) - \theta_{\Bcal}(\gamma)) \in \SO(2)$ and exact discrete Stokes additivity $\theta_{\Acal}(\partial\Omega) = \sum_{c\in\Omega}\theta_{\Acal}(\partial c)$ over elementary grid cells $c \subset \Omega$ (explicit formulas in Supplementary Section~S1.4).
    \item \emph{Linear-cost fingerprinting.} On a shared $d{=}2$ probe grid of $N_{\mathrm{enc}}$ encoders, single-model cell fluxes $\theta_{\Acal}(\partial c)$ and curvatures $\kappa_{\Acal}(c) = \theta_{\Acal}(\partial c)/\Area_{g_{\Acal}}(c)$ require $O(N_{\mathrm{enc}})$ passes and provide all $\binom{N_{\mathrm{enc}}}{2}$ pairwise flux differences by subtraction.
\end{enumerate}
\end{proposition}

Because planar rotations in $\SO(2)$ commute whereas $\SO(d)$ is non-Abelian for $d \ge 3$, orientation-matched $2$D slices cancel basepoint conjugation $\boldsymbol{P}_2(0)$ in~\eqref{eq:holonomy} and reduce matrix holonomy to additive scalar cell fluxes.

\para{Tangent Smoothing and Boundary Cropping.}
On patch-tokenized Vision Transformers (ViTs), raw finite differences across patch boundaries can render adjacent tangent bases nearly orthogonal and induce spurious reflection flips ($\det\Hcal < 0$, Fig.~\ref{fig:holonomy_aliasing}b). Simultaneously, standard clamped border padding concentrates filter weights on unaveraged edge pixels and injects artificial negative curvature even on pure white noise. Smoothing features with a truncated Gaussian ($\sigma{=}1.25$ cells, half-width $l_w{=}4$) and cropping the outer $m{=}4$ cell rings restore tangent continuity without reflection flips and eliminate boundary-padding bias to machine precision ($<10^{-12}$, Supplementary Section~S1.4 and Table~S2d).

\section{Local Orthogonal and Polar-Geodesic Atlases}
\label{sec:method}

\begin{figure*}[t]
\centering
\includegraphics{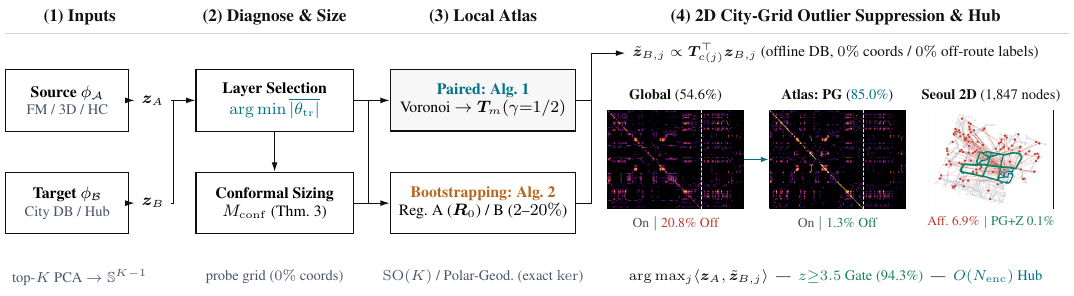}
\caption{Zero-retraining, coordinate-free alignment pipeline. \textbf{(1) Frozen Inputs.} Frozen foundation-model (FM), $3$D, and handcrafted (HC) embeddings are $\ell_2$-normalized and projected via calibration-only top-$K$ PCA onto $\mathbb{S}^{K-1}$. \textbf{(2) Diagnose and Size.} Smoothed, boundary-cropped ($\sigma{=}1.25$) Relative Polar Holonomy selects low-holonomy layers $(l_{\Acal}^*, l_{\Bcal}^*)$, while split-conformal calibration sizes $M_{\mathrm{conf}}$ (Theorem~\ref{thm:conformal}). \textbf{(3) Local Atlas.} Paired calibration fits spherical Voronoi charts (\textsc{Latent-SO} and polar midpoint \textsc{Latent-PG} at $\gamma{=}1/2$, Algorithm~\ref{alg:atlas}). Without dense target pairs, Sinkhorn-EM/FGW bootstraps from source prior $\boldsymbol{R}_0$ (Regime~A) or $2\%\text{--}20\%$ sparse seeds (Regime~B) in Algorithm~\ref{alg:fgw}. \textbf{(4) 2D City-Grid \& Hub.} Offline pre-transformation $\tilde{\boldsymbol{z}}_{B,j}$ sharpens the Seoul $[110\text{ On} \mid 50\text{ Off}]$ cosine matrix (\textsc{Global-SO} $54.6\%$ / $20.8\%$ off-route $\to$ \textsc{Latent-PG} $85.0\%$ / $1.3\%$) and suppresses $2$D distractors across $1{,}847$ city nodes (Local Affine $6.9\%$ red rays $\to$ \textsc{Latent-PG}+\textsc{Z-Gate} $0.1\%$ teal route, $94.3\%$ R@1 $<25\,\mathrm{m}$, Table~\ref{tab:ablation_cca_so}c).}
\label{fig:pipeline}
\end{figure*}

Our framework derives every stage from regularized spherical Voronoi charts (\textsc{Latent-SO} and \textsc{Latent-PG}, Algorithm~\ref{alg:atlas}), operating given paired calibration and budget $M$ (Fig.~\ref{fig:pipeline}, Table~\ref{tab:contract}), with each companion module resolving one obstruction from Theorems~\ref{thm:curvature}--\ref{thm:nullspace}. Offline layer selection widens the coherence radius $L_c$ (Section~\ref{sec:method_layer}), Sinkhorn-EM supplies the same M-step without dense target pairs (Section~\ref{sec:method_fgw}), canonical-hub anchoring accommodates $N_{\mathrm{enc}}{>}2$ encoders and degraded sensors (Section~\ref{sec:method_starhub}), and split-conformal sizing determines $M$ automatically (Section~\ref{sec:method_conformal}).

\begin{table}[t]
\caption{Operating Modes ($0\%$ Weight Updates and $0\%$ Target Coordinates)}
\label{tab:contract}
\centering
\footnotesize
\setlength{\tabcolsep}{1.0pt}
\renewcommand{\arraystretch}{1.02}
\begin{tabular*}{\columnwidth}{@{\extracolsep{\fill}}lll@{}}
\toprule
\textsc{Pipeline Mode} & \textsc{Pair Supervision} & \textsc{Calibration Input} \\
\midrule
Layer Selection (\S\ref{sec:method_layer}) & Zero ($O(N_{\mathrm{enc}})$) & Offline $2$D probe grid \\
Paired Atlas (Alg.~\ref{alg:atlas}) & Paired co-observations & Fixed chart budget $M$ \\
Boot.\ Reg.~A (Alg.~\ref{alg:fgw}) & Zero target pairs & Source prior + pools \\
Boot.\ Reg.~B (Alg.~\ref{alg:fgw}) & $2\text{--}20\%$ sparse seeds & Unpaired target pools \\
Canon.\ Hub (\S\ref{sec:method_starhub}) & $N_{\mathrm{enc}}{-}1$ hub atlases & Hub descriptors \\
Conf.\ Sizing (\S\ref{sec:method_conformal}) & Zero (\textsc{L1}) or cal.\ (\textsc{L4}) & Curve probes ($M{\in}\{1,4\}$) \\
\bottomrule
\end{tabular*}
\end{table}

\subsection{Curvature-Guided Layer Selection}
\label{sec:method_layer}
Self-supervised learning (SSL) blocks expand and flatten feature surfaces over depth, whereas final contrastive and masked heads contract area and amplify holonomy. Before fitting local frames, we choose $(l_{\Acal}^*, l_{\Bcal}^*) = \arg\min \overline{|\theta_{\mathrm{tr}}|}$, where $\overline{|\theta_{\mathrm{tr}}|} := \frac{1}{|\Omega_{\mathrm{tr}}|}\sum_{c \in \Omega_{\mathrm{tr}}}|\theta_{\mathrm{rel}}(\partial c)|$ is mean unsigned cell holonomy over offline $2$D cells $c \in \Omega_{\mathrm{tr}}$ ($\sigma{=}1.25$, $l_w{=}4$, $m{=}4$ crop, candidate block depths, zero test views, Section~\ref{sec:exp_depth}, Table~S2e).

\subsection{Regularized Orthogonal and Polar-Geodesic Charts}
\label{sec:method_atlas}
Three geometric principles guide our local chart solver. First, clustering target embeddings on the feature sphere forms charts without external state coordinates (unlike~\cite{lee2026rosetta} or \textsc{Coord-SO (Oracle)}): fitting relies only on paired correspondences (or Section~\ref{sec:method_fgw} bootstrapping), since accuracy depends on chart diameter within $L_c$ (Theorem~\ref{thm:curvature}, Corollary~\ref{cor:universal}), while joint clustering (\textsc{Latent-SO (Joint)}) mitigates sparse-target aliasing. Second, when chart samples are scarcer than feature dimensions, shrinking rotations toward a global anchor (\textsc{Latent-SO}) preserves unit conditioning and transpose inversion, whereas unconstrained ridge collapses unobserved directions and amplifies inversion noise. Third, anchoring ridge regression to the chart rotation and taking its polar midpoint (\textsc{Latent-PG}) captures local stretch with shared-null-space isometry and no tuned parameters.

Given $N$ normalized PCA-projected calibration pairs $\{(\boldsymbol{z}_{A,i}, \boldsymbol{z}_{B,i})\}_{i=1}^N \subset \mathbb{S}^{K-1}$ and $M$ spherical $k$-means centroids $\{\boldsymbol{c}_m\}$ on $\{\boldsymbol{z}_{B,i}\}$, we weight pairs in Algorithm~\ref{alg:atlas} by Gaussian kernel $w_{i,m}$ at bandwidth $c_\sigma$ and shrink local cross-covariance toward global Procrustes $\boldsymbol{R}_{\mathrm{global}}$ with weight $\mu_m := \lambda_d \bar{w}_m / K$ ($\bar{w}_m := \sum_i w_{i,m}$, $\lambda_d{=}0.05$). Even when small $c_\sigma$ pushes Kish effective size $N_{\mathrm{eff},m} = (\sum_i w_{i,m})^2 / \sum_i w_{i,m}^2$ below $K$, shrinkage guarantees a unique rotation $\boldsymbol{R}_m \in \SO(K)$ (\textsc{Latent-SO}, $\mathrm{cond}{=}1$, inverse $\boldsymbol{R}_m^\top$) under acute alignment (Supplementary Section~S1.6). Defining weighted covariance $\boldsymbol{G}_m := \sum_i w_{i,m}\boldsymbol{z}_{B,i}\boldsymbol{z}_{B,i}^\top$ and cross-covariance $\boldsymbol{C}_m := \sum_i w_{i,m}\boldsymbol{z}_{B,i}\boldsymbol{z}_{A,i}^\top$, zero-prior ridge $\boldsymbol{W}_m^{(0)} = (\boldsymbol{G}_m + \mu_m\boldsymbol{I}_K)^{-1}\boldsymbol{C}_m$ maps $\ker(\boldsymbol{G}_m)$ to zero, becoming singular for $N < K$ and ill-conditioned ($\mathrm{cond} \sim 10^3$) for $N_{\mathrm{eff},m} < K \le N$. Anchoring ridge to $\boldsymbol{R}_m$ (Proposition~\ref{prop:polargeo}) resolves both defects.

\begin{proposition}[Orthogonal-Prior Ridge and Polar-Geodesic Conditioning]
\label{prop:polargeo}
For chart $m$ with weights $w_{i,m} \ge 0$ ($\bar{w}_m > 0$), $\mu_m = \lambda_d\bar{w}_m / K > 0$, and rotation anchor $\boldsymbol{R}_m \in \SO(K)$, the strictly convex orthogonal-prior ridge problem $\min_{\boldsymbol{W}} \sum_i w_{i,m}\|\boldsymbol{W}^\top\boldsymbol{z}_{B,i} - \boldsymbol{z}_{A,i}\|_2^2 + \mu_m\|\boldsymbol{W} - \boldsymbol{R}_m\|_F^2$ has the unique closed-form minimizer
\begin{equation}
\label{eq:orth_prior_ridge}
    \boldsymbol{W}_m \;=\; (\boldsymbol{G}_m + \mu_m\boldsymbol{I}_K)^{-1}(\boldsymbol{C}_m + \mu_m\boldsymbol{R}_m).
\end{equation}
Let $\boldsymbol{W}_m = \boldsymbol{U}_m\boldsymbol{\Sigma}_m\boldsymbol{V}_m^\top$ be its thin SVD. Then (full proof in Supplementary Section~S1.6):
\begin{enumerate}[leftmargin=1.3em,topsep=1pt,itemsep=1pt]
    \item \emph{Null-space isometry.} On every $\boldsymbol{v} \in \ker(\boldsymbol{G}_m)$, zero-prior ridge collapses $(\boldsymbol{W}_m^{(0)})^\top\boldsymbol{v} = \mathbf{0}$, whereas~\eqref{eq:orth_prior_ridge} preserves $\boldsymbol{W}_m^\top \boldsymbol{v} = \boldsymbol{R}_m^\top \boldsymbol{v}$ isometrically. Under the acute-alignment condition below, the polar geodesic $\boldsymbol{T}_m(\gamma)$ preserves $\boldsymbol{T}_m(\gamma)^\top \boldsymbol{v} = \boldsymbol{R}_m^\top \boldsymbol{v}$ for all $\gamma \in [0, 1]$ on $\ker(\boldsymbol{G}_m) \cap \boldsymbol{R}_m\ker(\boldsymbol{C}_m)$ ($\dim \ge K{-}2N$ when $2N < K$), with all remaining directions bounded below by $\sigma_K(\boldsymbol{W}_m)^\gamma > 0$ (Supp.\ S1.6).
    \item \emph{Orientation-preserving invertibility.} Under acute alignment $\eta_m := \lambda_{\min}(\tfrac{1}{2}(\boldsymbol{R}_m^\top\boldsymbol{C}_m + \boldsymbol{C}_m^\top\boldsymbol{R}_m)) + \mu_m > 0$ (singular-value lower bound in Supplementary Section~S1.6), $\boldsymbol{W}_m$ is nonsingular with $\det(\boldsymbol{W}_m) > 0$, so its polar factor $\boldsymbol{Q}_m := \boldsymbol{U}_m\boldsymbol{V}_m^\top$ lies in $\SO(K)$.
    \item \emph{Polar geodesic and exact inversion.} Under the same acute-alignment condition, for exponent $\gamma \in [0, 1]$, the polar-geodesic map $\boldsymbol{T}_m(\gamma) := \boldsymbol{U}_m\boldsymbol{\Sigma}_m^\gamma\boldsymbol{V}_m^\top = \boldsymbol{Q}_m\boldsymbol{P}_m^\gamma$ ($\boldsymbol{P}_m := \boldsymbol{V}_m\boldsymbol{\Sigma}_m\boldsymbol{V}_m^\top \succ \boldsymbol{0}$) smoothly connects the ridge-whitened rotation $\boldsymbol{Q}_m$ ($\gamma{=}0^+$, $\mathrm{cond}{=}1$) to the affine map $\boldsymbol{W}_m$ ($\gamma{=}1$), admits the closed-form inverse $\boldsymbol{T}_m(\gamma)^{-\top} = \boldsymbol{U}_m\boldsymbol{\Sigma}_m^{-\gamma}\boldsymbol{V}_m^\top$, remains bounded below by $\sigma_K(\boldsymbol{W}_m)^\gamma$ everywhere, and scales conditioning as $\mathrm{cond}(\boldsymbol{T}_m(\gamma)) = \mathrm{cond}(\boldsymbol{W}_m)^\gamma$.
\end{enumerate}
\end{proposition}

The midpoint $\gamma{=}1/2$ defines \textsc{Latent-PG} ($\boldsymbol{T}_m(1/2) = \boldsymbol{U}_m\boldsymbol{\Sigma}_m^{1/2}\boldsymbol{V}_m^\top$, $\lambda_d{=}0.05$), bridging the ridge-whitened polar factor $\boldsymbol{Q}_m$ and orthogonal-prior affine map $\boldsymbol{W}_m$ (Table~S8d). It cuts conditioning to $\sqrt{\mathrm{cond}(\boldsymbol{W}_m)}$ while maintaining shared-null-space isometry and non-collapsing norms against off-support distractors (Section~\ref{sec:exp_ablations}).

Finally, clustering the target database in its native space reduces online lookup to a single inner product in $O(N_{\mathrm{db}}K)$ time with $O(MK^2)$ storage: we precompute normalized database vectors $\tilde{\boldsymbol{z}}_{B,j} \propto \boldsymbol{T}_{c(j)}(\gamma)^\top\boldsymbol{z}_{B,j}$ offline and retrieve queries online via
\begin{equation}
\label{eq:prerot_identity}
    \hat{j}(x_{\mathrm{q}}) \;=\; \arg\max_{j \le N_{\mathrm{db}}} \bigl\langle \boldsymbol{z}_A(x_{\mathrm{q}}),\; \tilde{\boldsymbol{z}}_{B,j} \bigr\rangle.
\end{equation}
For in-distribution retrieval, we can optionally add \emph{inductive} CSLS~\cite{conneau2018word}, which precomputes calibration-only hubness $r_{\mathrm{db}}(j) := \frac{1}{k}\sum_{i \in \mathcal{N}_k^{\mathrm{cal}}(j)} \langle \boldsymbol{z}_{A,i}, \tilde{\boldsymbol{z}}_{B,j}\rangle$ over the top-$k$ calibration neighbors $\mathcal{N}_k^{\mathrm{cal}}(j)$ of $\tilde{\boldsymbol{z}}_{B,j}$ without test-batch access and scores $2\langle \boldsymbol{z}_A(x_{\mathrm{q}}), \tilde{\boldsymbol{z}}_{B,j}\rangle - r_{\mathrm{db}}(j)$ in $O(N_{\mathrm{db}}K)$ time (omitting the query-only neighborhood constant across $j$), keeping raw cosine~\eqref{eq:prerot_identity} as the default under domain shift (Section~\ref{sec:exp_ablations}).

\para{Relation to Shallow MLPs and Few-Shot Adapters.}
Shallow nonlinear adapters (such as GELU ResMLP) outperform global maps in-distribution, indirectly confirming that curved embeddings require piecewise-affine local charts. However, unconstrained MLPs differ structurally from \textsc{Latent-PG} in three ways. First, offline target-database pre-transformation ($B{\to}A$) prevents shifted out-of-distribution queries from traversing calibration-fitted nonlinear weights, whereas under sparsity or shift the orthogonal prior~\eqref{eq:orth_prior_ridge} keeps $\boldsymbol{W}_m$ exact on $\ker(\boldsymbol{G}_m)$ and $\boldsymbol{T}_m(1/2)$ non-collapsing everywhere (Proposition~\ref{prop:polargeo}) while avoiding local anchor-memorization shortcuts (Remark~\ref{rem:memorization}). Second, MLPs lack a closed-form well-conditioned inverse for $0$-pair hub synthesis~\eqref{eq:hub_inversion}. Third, unlike weight-space adapters (LoRA) requiring backbone gradients or feature-space MLPs requiring iterative stochastic optimization (even in database-side $B{\to}A$ form), we fit Algorithm~\ref{alg:atlas} in closed form with exact Polar SVD M-steps during unpaired or few-shot bootstrapping (Algorithm~\ref{alg:fgw}).

\begin{algorithm}[t]
\caption{Local Orthogonal (\textsc{Latent-SO}) and Polar-Geodesic (\textsc{Latent-PG}, $\gamma{=}1/2$) Atlas}
\label{alg:atlas}
\begin{algorithmic}[1]
\raggedright
\REQUIRE Calibration pairs $\{(x_i^{\Acal}, x_i^{\Bcal})\}_{i=1}^N$, target database $\{x_j^{\Bcal}\}_{j=1}^{N_{\mathrm{db}}}$, budget $M$, bandwidth $c_\sigma$, shrinkage $\lambda_d{=}0.05$, mode (\textsc{SO} or \textsc{PG} with $\gamma{=}1/2$).
\ENSURE Pre-transformed database $\{\tilde{\boldsymbol{z}}_{B,j}\}_{j=1}^{N_{\mathrm{db}}}$ and exact inverses $\{\boldsymbol{T}_m^{-\top}\}_{m=1}^M$.
\STATE $\ell_2$-normalize frozen features, fit top-$K$ PCA on calibration pairs, and project/re-normalize pairs $\{\boldsymbol{z}_{A,i}, \boldsymbol{z}_{B,i}\}$, database $\{x_j^{\Bcal}\}$, and queries $x_{\mathrm{q}}$ onto $\mathbb{S}^{K-1}$.
\STATE Compute global prior $\boldsymbol{R}_{\mathrm{global}} \leftarrow \Polar_{\SO}(\sum_{i=1}^N \boldsymbol{z}_{B,i}\boldsymbol{z}_{A,i}^\top)$.
\IF{$M = 1$}
    \STATE Set $c(j) \equiv 1$, $w_{i,1}\equiv 1$, $\mu_1 \leftarrow \lambda_d N / K$, $\boldsymbol{C}_1 \leftarrow \sum_i \boldsymbol{z}_{B,i}\boldsymbol{z}_{A,i}^\top$, $\boldsymbol{R}_1 \leftarrow \boldsymbol{R}_{\mathrm{global}}$, and form $(\boldsymbol{T}_1, \boldsymbol{T}_1^{-\top})$ via Step~10.
\ELSE
    \STATE Cluster $\{\boldsymbol{z}_{B,i}\}$ via fixed-seed spherical $k$-means into centroids $\{\boldsymbol{c}_m\}_{m=1}^M$; set $\sigma_B \leftarrow \max(c_\sigma\,\mathrm{med}_m\min_{k\neq m}\|\boldsymbol{c}_m{-}\boldsymbol{c}_k\|_2,\, 10^{-4})$.
    \FOR{$m = 1$ {\bfseries to} $M$}
        \STATE $w_{i,m} \leftarrow \exp(-\|\boldsymbol{z}_{B,i}-\boldsymbol{c}_m\|_2^2 / (2\sigma_B^2))$, $\bar{w}_m \leftarrow \sum_i w_{i,m}$, $\mu_m \leftarrow \lambda_d \bar{w}_m / K$.
        \STATE $\boldsymbol{C}_m \leftarrow \sum_i w_{i,m}\boldsymbol{z}_{B,i}\boldsymbol{z}_{A,i}^\top$, $\boldsymbol{R}_m \leftarrow \Polar_{\SO}(\boldsymbol{C}_m + \mu_m\boldsymbol{R}_{\mathrm{global}})$.
        \STATE \textbf{if} \textsc{SO} \textbf{then} $(\boldsymbol{T}_m, \boldsymbol{T}_m^{-\top}) \leftarrow (\boldsymbol{R}_m, \boldsymbol{R}_m)$ \textbf{else} solve $\boldsymbol{W}_m \leftarrow (\boldsymbol{G}_m + \mu_m\boldsymbol{I}_K)^{-1}(\boldsymbol{C}_m + \mu_m\boldsymbol{R}_m)$ with $\boldsymbol{G}_m = \sum_i w_{i,m}\boldsymbol{z}_{B,i}\boldsymbol{z}_{B,i}^\top$, and if $\det(\boldsymbol{W}_m) \le 0$ set $(\boldsymbol{T}_m, \boldsymbol{T}_m^{-\top}) \leftarrow (\boldsymbol{R}_m, \boldsymbol{R}_m)$, else take thin SVD $\boldsymbol{U}_m\boldsymbol{\Sigma}_m\boldsymbol{V}_m^\top \leftarrow \boldsymbol{W}_m$, floor $\tilde{\sigma}_k \leftarrow \max(\sigma_k, 10^{-9})$, and set $(\boldsymbol{T}_m, \boldsymbol{T}_m^{-\top}) \leftarrow (\boldsymbol{U}_m\tilde{\boldsymbol{\Sigma}}_m^\gamma\boldsymbol{V}_m^\top, \boldsymbol{U}_m\tilde{\boldsymbol{\Sigma}}_m^{-\gamma}\boldsymbol{V}_m^\top)$.
    \ENDFOR
\ENDIF
\STATE \textbf{Offline:} Assign $c(j) = \arg\max_m \langle \boldsymbol{z}_{B,j}, \boldsymbol{c}_m \rangle$ ($M{>}1$); store unit vector $\tilde{\boldsymbol{z}}_{B,j} = \boldsymbol{T}_{c(j)}^\top \boldsymbol{z}_{B,j} / \|\boldsymbol{T}_{c(j)}^\top \boldsymbol{z}_{B,j}\|_2$.
\STATE \textbf{Online:} Return $\arg\max_{j \le N_{\mathrm{db}}} \langle \boldsymbol{z}_A(x_{\mathrm{q}}), \tilde{\boldsymbol{z}}_{B,j} \rangle$ (or leak-free inductive CSLS for in-distribution queries) in $O(N_{\mathrm{db}}K)$.
\end{algorithmic}
\end{algorithm}

\subsection{Unpaired and Few-Shot Atlas Bootstrapping}
\label{sec:method_fgw}
Even without dense correspondences in a new scene, encoders preserve local neighborhood clusters as global rotation drifts across distant regions. In Algorithm~\ref{alg:fgw}, we exploit this continuity by pairing soft neighborhood matching with coarse-to-fine chart refinement: we assign probabilistic matches via entropic Sinkhorn transport in the E-step while chart budgets refine across $M_{\mathrm{st}} \in (1,4,16,M)$ (setting $M{=}M_{\mathrm{conf}}$ when exchangeable) with parent-frame shrinkage in the M-step. Optionally, the E-step couples cosine similarity with unimodal relational kernels $(\boldsymbol{C}_A,\boldsymbol{C}_B)$ and multi-hop $k$-NN diffusion graphs $(\boldsymbol{K}_A,\boldsymbol{K}_B)$ via Fused Gromov--Wasserstein (FGW) transport with mixing weight $\gamma_{\mathrm{gw}} \in [0,1]$~\cite{memoli2011gromov,cuturi2013sinkhorn,vayer2019fused,peyre2019computational} (exact step equations and annealing schedules appear in Supplementary Section~S2).

We separate two bootstrapping regimes depending on initialization quality. \emph{Regime~A (in-basin prior, $0$ target pairs)} starts from a source-sector prior $\boldsymbol{R}_0$ with empty target seeds $\mathcal{S}_{\mathrm{seed}}$. In contrast, \emph{Regime~B (out-of-basin shift)} anchors $2\%\text{--}20\%$ sparse target seeds by progressively expanding the active PCA subspace from $K_0$ to $K$ during global warm-start $\boldsymbol{R}_0 \in \SO(K)$ prior to the multi-chart stages (Supplementary Section~S2). Each EM iteration costs $O(N^2 K + M(NK^2 + K^3))$ at $\gamma_{\mathrm{gw}}{=}0$ plus $O(N^3)$ when $\gamma_{\mathrm{gw}}{>}0$ ($1.2\text{--}1.8\,\mathrm{s}$ total on GPU for $N \le 1{,}269$). Applying Proposition~\ref{prop:polargeo} ($\gamma{=}1/2$) in the M-step extends Algorithm~\ref{alg:fgw} to unpaired \textsc{Latent-PG}. Meanwhile, the reciprocal nearest-neighbor rate (\texttt{MutualNN}) and aligned kernel correlation ($\mathrm{GW}_r$) detect out-of-basin collapse without labels.

\begin{algorithm}[t]
\caption{Two-Regime Coarse-to-Fine Sinkhorn-EM / FGW Bootstrapping}
\label{alg:fgw}
\begin{algorithmic}[1]
\raggedright
\REQUIRE Unpaired target pools $\boldsymbol{Z}_A \in \R^{N_A \times K}, \boldsymbol{Z}_B \in \R^{N_B \times K}$, budget $M$, source prior (Regime~A) or sparse seeds $\mathcal{S}_{\mathrm{seed}}$ (Regime~B, $\emptyset$ in Regime~A), M-step mode (\textsc{SO} or \textsc{PG} at $\gamma{=}1/2$).
\ENSURE Bootstrapped atlas $\{\boldsymbol{c}_m, \boldsymbol{T}_m\}_{m=1}^{M}$ and unsupervised diagnostics $(\mathrm{MutualNN}, \mathrm{GW}_r)$.
\STATE Build unimodal kernels $(\boldsymbol{C}_A,\boldsymbol{C}_B)$ and multi-hop soft $k$-NN diffusion $(\boldsymbol{K}_A,\boldsymbol{K}_B)$ ($0\%$ target coords/pairs).
\STATE Initialize $\boldsymbol{R}_0 \in \SO(K)$ via progressive $K_0{\to}K$ Sinkhorn-EM/FGW lifting from $\mathcal{S}_{\mathrm{seed}}$ in Regime~B (or source prior in Regime~A), $\tilde{\boldsymbol{Z}}_B \leftarrow \boldsymbol{Z}_B \boldsymbol{R}_0$, $\boldsymbol{P}$ via cosine Sinkhorn on $\boldsymbol{Z}_A\tilde{\boldsymbol{Z}}_B^\top$, and parent $\{\mathbf{0}, \boldsymbol{R}_0\}$.
\FOR{unique stage $M_{\mathrm{st}} \in (1, 4, 16, M)$ ($\le M$) in $\R^K$ with annealed $\tau_z$}
    \STATE Fit $M_{\mathrm{st}}$ spherical centroids $\{\boldsymbol{c}_m\}$ on $\boldsymbol{Z}_B$ and inherit nearest parent $\boldsymbol{R}_{p(m)}^{\mathrm{prev}}$.
    \FOR{EM iteration}
        \STATE \textbf{E-step.} Combine standardized $\boldsymbol{Z}_A \tilde{\boldsymbol{Z}}_B^\top$ ($1{-}\gamma_{\mathrm{gw}}$) with GW coupling over $(\boldsymbol{C},\boldsymbol{K})$ ($\gamma_{\mathrm{gw}}$, skipped whenever $\gamma_{\mathrm{gw}}{=}0$); solve log-Sinkhorn $\boldsymbol{P}$ at $\tau_z$ (clamping $\mathcal{S}_{\mathrm{seed}}$ if given).
        \STATE Set barycentric $\bar{\boldsymbol{z}}_{A,j} = \boldsymbol{s}_j / \max(\|\boldsymbol{s}_j\|_2, 10^{-8})$ ($\boldsymbol{s}_j = \sum_u P_{u,j}\boldsymbol{z}_{A,u}$) and confidence $p_j = \max_u P_{u,j}/\sum_u P_{u,j}$.
        \STATE \textbf{M-step.} Update each $\boldsymbol{R}_m \in \SO(K)$ via Gaussian-, confidence-, and seed-weighted Polar SVD with parent prior $\boldsymbol{R}_{p(m)}^{\mathrm{prev}}$ (and apply Proposition~\ref{prop:polargeo} with $\gamma{=}1/2$ for \textsc{Latent-PG}, Supp.\ S2); set $\tilde{\boldsymbol{z}}_{B,j} \leftarrow \boldsymbol{T}_{c(j)}^\top \boldsymbol{z}_{B,j} / \|\boldsymbol{T}_{c(j)}^\top \boldsymbol{z}_{B,j}\|_2$.
    \ENDFOR
    \STATE Update parent atlas $\{\boldsymbol{c}_m^{\mathrm{prev}}, \boldsymbol{R}_m^{\mathrm{prev}}\} \leftarrow \{\boldsymbol{c}_m, \boldsymbol{R}_m\}$.
\ENDFOR
\end{algorithmic}
\end{algorithm}

\subsection{Canonical-Hub Closure, Inversion, and Sensor Fusion}
\label{sec:method_starhub}
Linking encoders through one shared canonical hub replaces quadratic calibration with linear maps and enables informative sensors to compensate for degraded channels: anchoring $N_{\mathrm{enc}}{-}1$ non-hub encoders onto $\mathcal{M}^* \subset \mathbb{S}^{K-1}$ yields $N_{\mathrm{enc}}{-}1$ atlases for zero-direct-pair hub retrieval and native-space synthesis across all encoder pairs (Corollary~\ref{cor:universal}). For a query $x$ from encoder $k$, we locate its nearest Voronoi centroid $c_k(x) = \arg\max_m \langle \boldsymbol{z}^{(k)}(x), \boldsymbol{c}_m^{(k)} \rangle$ in $O(MK)$ time and map it onto the unit hub sphere as $\hat{\boldsymbol{h}}^{(k)}(x) \propto \boldsymbol{T}_{c_k(x)}^{(k)\top}\boldsymbol{z}^{(k)}(x)$ ($\|\hat{\boldsymbol{h}}^{(k)}(x)\|_2{=}1$). Hub retrieval computes $\langle \hat{\boldsymbol{h}}^{(a)}(x_{\mathrm{q}}), \hat{\boldsymbol{h}}^{(b)}(x_j)\rangle$, while native-space synthesis into target encoder $b$ identifies the nearest normalized hub centroid of encoder $b$, $\bar{\boldsymbol{h}}_m^{(b)} \propto \boldsymbol{T}_m^{(b)\top}\boldsymbol{c}_m^{(b)}$ ($\|\bar{\boldsymbol{h}}_m^{(b)}\|_2{=}1$), and applies its closed-form inverse as
\begin{equation}
\label{eq:hub_inversion}
\begin{aligned}
    m_b^* &= \arg\max_m \bigl\langle \hat{\boldsymbol{h}}^{(a)}(x_{\mathrm{q}}),\, \bar{\boldsymbol{h}}_m^{(b)} \bigr\rangle, \\
    \hat{\boldsymbol{z}}^{(a \to b)}(x_{\mathrm{q}}) &\propto \boldsymbol{T}_{m_b^*}^{(b)-\top}\hat{\boldsymbol{h}}^{(a)}(x_{\mathrm{q}}).
\end{aligned}
\end{equation}
Along the polar midpoint, linear inverse error amplification is bounded by $\sigma_K(\boldsymbol{W}_m)^{-1/2}$ and spherical sensitivity scales as $\mathrm{cond}(\boldsymbol{W}_m)^{1/2}$ (Proposition~\ref{prop:polargeo}, Supplementary Section~S1.6), whereas zero-prior local affine charts contract unobserved directions toward zero and strongly amplify hub perturbations through $\boldsymbol{T}_b^{-\top}$. Fitting a separate reverse atlas per encoder also scales as $O(N_{\mathrm{enc}})$, yet doubles storage and loses exact algebraic cycle consistency ($\boldsymbol{T}_m^{-\top}\boldsymbol{T}_m^\top{=}\boldsymbol{I}_K$), so polar-geodesic charts invert in closed form from one atlas (Proposition~\ref{prop:polargeo}).

To suppress physically degraded channels automatically without target-condition calibration, we fuse $L$ co-located sensors on the hub using a softmax over the peak-to-sidelobe $z$-score of each channel,
\begin{equation}
\label{eq:unified_fusion}
    \tilde{\boldsymbol{z}}_{\mathrm{fuse}}(x) \propto \sum_{k=1}^{L} w_k(x)\,\hat{\boldsymbol{h}}^{(k)}(x),
    \;\|\tilde{\boldsymbol{z}}_{\mathrm{fuse}}(x)\|_2{=}1,
\end{equation}
\begin{equation}
\label{eq:sharpness_weight}
    w_k(x) \;\propto\; \exp\!\bigl(z_k(x)\bigr), \quad z_k(x) := \frac{\max_j s_{k,j} - \mu(s_k)}{\sigma(s_k) + 10^{-8}},
\end{equation}
where $s_{k,j} = \langle \hat{\boldsymbol{h}}^{(k)}(x), \boldsymbol{z}_j^* \rangle$ against hub database descriptors $\{\boldsymbol{z}_j^*\}_{j=1}^{N_{\mathrm{db}}}$, with database mean $\mu(s_k)$ and standard deviation $\sigma(s_k)$. Because physical fiber collapse (Theorem~\ref{thm:nullspace}) flattens the aligned similarity spectrum of a degraded sensor,~\eqref{eq:sharpness_weight} shifts weight toward informative modalities automatically.

\subsection{Split-Conformal Chart Sizing}
\label{sec:method_conformal}
Stronger curvature mismatch demands finer Voronoi cells (Theorem~\ref{thm:curvature}), so a low-budget probe forecasts error decay across chart counts and inflates it by a held-out calibration factor into a distribution-free upper envelope without target cross-validation~\cite{vovk2005algorithmic,angelopoulos2023conformal}. Given predicted error curve $\hat{e}_{n+1}(M)$ over candidate budgets $\mathcal{G} = \{M_1 < \dots < M_{\max}\}$ and monotone running-minimum $\bar{e}_j(M) := \min_{m \in \mathcal{G},\, m \le M} e_j(m) > 0$, we score calibration pairs $j \le n$ by worst-case log-error ratio across $\mathcal{G}$ and scale $\hat{e}_{n+1}$ by its $\lceil(n{+}1)(1{-}\alpha)\rceil$-th order statistic $q_{1-\alpha}$,
\begin{align*}
    \xi_j^{\sup} &:= \max_{M \in \mathcal{G}} \log\bigl(\bar{e}_j(M)/\hat{e}_j(M)\bigr), \\
    \hat{e}_{\mathrm{hi}}(M) &:= \hat{e}_{n+1}(M)\exp(q_{1-\alpha}).
\end{align*}
Because $\bar{e}_j(M) \le \epsilon^*$ guarantees a budget $m \le M$ whose raw error meets target threshold $\epsilon^*$, we let $M_{\mathrm{conf}} := \min\{M \in \mathcal{G} : \hat{e}_{\mathrm{hi}}(M) \le \epsilon^*\}$ when feasible, defining the fallback selector $M_{\mathrm{fb}} := M_{\mathrm{conf}}$ when $\{M \in \mathcal{G} : \hat{e}_{\mathrm{hi}}(M) \le \epsilon^*\} \neq \emptyset$ and $M_{\mathrm{fb}} := M_{\max}$ otherwise.

\begin{theorem}[Split-Conformal Coverage for Chart Sizing]
\label{thm:conformal}
Let $\{(\bar{e}_j, \hat{e}_j)\}_{j=1}^{n+1}$ be exchangeable calibration and deployment error curves over finite $\mathcal{G}$ with $\bar{e}_j(M), \hat{e}_j(M) > 0$ and independently fitted predictor $\hat{e}$. For $\alpha \in [1/(n{+}1), 1)$, the upper envelope $\hat{e}_{\mathrm{hi}}$ holds simultaneously across all candidate budgets with $\mathbb{P}(\forall M \in \mathcal{G},\, \bar{e}_{n+1}(M) \le \hat{e}_{\mathrm{hi}}(M)) \ge 1 - \alpha$, and the $M_{\max}$-fallback rule satisfies $\mathbb{P}(\bar{e}_{n+1}(M_{\mathrm{fb}}) \le \epsilon^*) \ge 1 - \alpha - \mathbb{P}(\bar{e}_{n+1}(M_{\max}) > \epsilon^*)$ (non-fallback bound and proof in Supplementary Section~S1.5).
\end{theorem}

We implement Theorem~\ref{thm:conformal} under a $3$-way scene or room split (fit, calibrate, and test) across Physically Based Rendering (PBR) grids and $6$-DoF ScanNet++ rooms as a realistic multi-pair stress test under dyadic encoder sharing and cross-scene shift. We compare three error predictors (zero-target holonomy \textsc{L1}, $1$-chart probe \textsc{L3}, and $M{\in}\{1,4\}$ slope probe \textsc{L4}) against budget-matched constant-$M$ (\textsc{FixedEx}) and \textsc{Target 5-Fold CV} (full protocol and ablations in Supplementary Section~S2 and Table~S4).

\section{Empirical Validation}
\label{sec:experiments}

\begin{figure*}[b]
\centering
\includegraphics{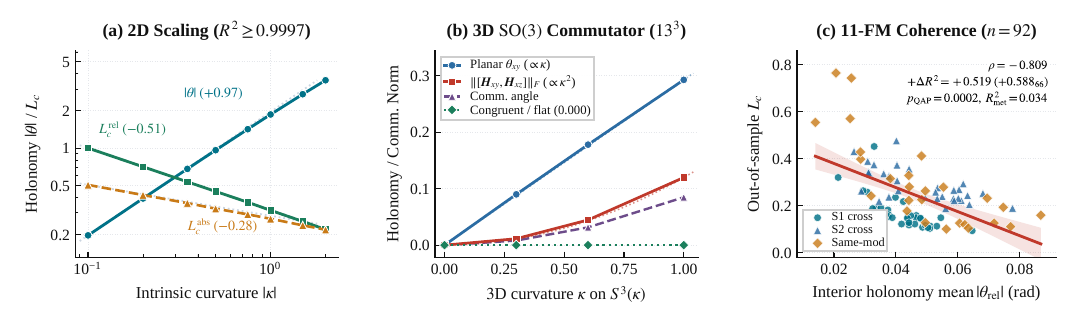}
\caption{Verification of Theorem~\ref{thm:curvature} and Proposition~\ref{prop:holonomy}. \textbf{(a)} $2$D analytic scaling ($|\kappa| \in [0.1, 2.0]$) follows $+1.00$ ($|\theta|$), $-0.50$ ($L_c^{\mathrm{rel}}$), and $-0.25$ ($L_c^{\mathrm{abs}}$) laws ($R^2 \ge 0.9997$). \textbf{(b)} Volumetric $3$D $\SO(3)$ controls ($13^3$) recover $\kappa$ planar holonomy, $\kappa^2$ commutator scaling, and $0.000$ congruent cancellation. \textbf{(c)} Boundary-cropped $11$-FM audit ($n{=}92$ / pure $n{=}66$, $m{=}4$, QAP): controlling for metric stretch, interior holonomy explains OOS coherence radius $L_c$ ($+\Delta R^2{=}+0.519 / +0.588$, $\rho{=}-0.809$, $p_{\mathrm{QAP}}{=}0.0002$) and ResMLP OOD error ($+\Delta R^2{=}+0.355 / +0.288$, Table~S2c).}
\label{fig:scaling}
\end{figure*}

We test Claims~\textbf{C1}--\textbf{C3} under Table~\ref{tab:contract} ($0\%$ weight updates, $0\%$ target coordinates) along three questions: whether $|\Delta\kappa|$ governs global failure (Sections~\ref{sec:exp_setup}--\ref{sec:exp_depth}), whether latent charts transfer across domains (Sections~\ref{sec:exp_vision}--\ref{sec:exp_fgw}), and whether hub fusion and polar geodesics curb null-spaces and distractors (Sections~\ref{sec:exp_starhub}--\ref{sec:exp_ablations}).

\subsection{Experimental Scope and Protocol}
\label{sec:exp_setup}

\para{Testbeds and Encoders.}
We evaluate analytic manifolds ($25{\times}25$ surfaces in $\R^{32}$, $|\kappa| \in [0.1, 2.0]$, and $13^3$ volumetric $\SO(3)$ grids $S^3(\kappa), S^2{\times}\R$) and five benchmark suites (synthetic PBR in~(1) and real-world datasets in~(2)--(5), Table~S1).
(1)~Four Physically Based Rendering (PBR) grids ($25{\times}25$ S1 Courtyard sphere and $21{\times}21$ S2 plane for $n{=}92$, along with Gallery and Industrial $25{\times}25$ spheres) span $11$ main-audit frozen vision FMs (DINOv2-B/L~\cite{oquab2024dinov2}, DINOv3-B/L~\cite{simeoni2025dinov3}, SigLIP~\cite{zhai2023siglip}, SigLIP2~\cite{tschannen2025siglip2}, CLIP-ViT-L~\cite{radford2021clip}, MAE-ViT-L~\cite{he2022mae}, DepthAnythingV2-B [DA2-B]~\cite{yang2024depthanythingv2}, ConvNeXt-L-DINOv3, ConvNeXt-L-CLIP~\cite{liu2022convnext}), plus DINOv2-S ($12$ FMs in Table~S2d) and $7$ null/random controls.
(2)~ScanNet++~\cite{yeshwanth2023scannetpp} spans $4$ handheld $6$-DoF rooms ($600$ frames/room, $8$ FMs, $224$ pairs).
(3)~ViViD++~\cite{lee2022vivid} (Campus $3.6\,\mathrm{km}$ Day/Night loops and City) and HeLiPR~\cite{jung2024helipr} combine FMs, VPR specialists (MegaLoc~\cite{berton2025megaloc}, EigenPlaces~\cite{berton2023eigenplaces}, CosPlace~\cite{berton2022cosplace}), $3$D MinkLoc3Dv2~\cite{komorowski2022minklocv2}, Event-FM, and handcrafted Scan Context~\cite{kim2018scancontext}, M2DP~\cite{he2016m2dp}, and HOG-Color~\cite{dalal2005hog}.
(4)~KITTI-360~\cite{liao2023kitti360} evaluates DINOv2-L$\to$DINOv3-L on Sequence~\texttt{0010} ($3{,}026$ frames, $1{,}513$ cal/$1{,}513$ test) together with $2$D parallel-street OOD gating on Sequence~\texttt{0005} ($1{,}947$ frames, $747{\times}944\,\mathrm{m}$).
(5)~Two $2$D public street-view city grids test unseen off-route outlier suppression: Downtown Seoul ($1.31{\times}1.60\,\mathrm{km}$, $6{,}497$ views across $1{,}847$ nodes, $1{,}981$ HeLiPR \texttt{Town02} scans [$2023$] $\to 2{,}348$ \texttt{Town03} scans) and Toronto cross-season Boreas ($2.1{\times}2.7\,\mathrm{km}$, $8{,}768$ views across $2{,}918$ nodes, Winter $\to 1{,}750$ Summer scans, Table~S9e).

\para{Baselines and Evaluation Protocol.}
Features are $\ell_2$-normalized, projected onto calibration-only top-$K$ PCA (or unsupervised target-DB PCA on unlabeled bootstrap and city pools), and re-normalized onto $\mathbb{S}^{K-1}$. We compare \textsc{Global-SO}~\cite{umeyama1991least}, $\mathrm{I0T}_{\mathrm{post}}$~\cite{an2025i0t}, Global Ridge, Whitened CCA~\cite{hotelling1936cca}, matched Local Ridge Affine ($c_\sigma{=}0.50, \lambda_d{=}0.05$), RelRep~\cite{moschella2023relative}, RBF KRR, ResMLP (and direction-matched \textsc{DB-MLP}), and offline \textsc{Coord-SO (Oracle)} (distinct from online Soft-EM \textsc{Rosetta}~\cite{lee2026rosetta}) against \textsc{Latent-SO} and \textsc{Latent-PG} ($\gamma{=}1/2$). Separating \emph{within-environment fitting} from \emph{cross-environment transfer}, we report ensembles (Tables~\ref{tab:stress}--\ref{tab:sparse_ext}), single-pair parity (Tables~\ref{tab:scannetpp}, \ref{tab:ablation_cca_so}), $1$-core Ryzen~9 5900XT timings (Table~\ref{tab:stress}, Supp.~S2), and $95\%$ CIs (Tables~S2c, S9d), with scripts developed using AI assistance~\cite{google2026gemini}.

\begin{table}[t]
\caption{Indoor $6$-DoF ScanNet++ Retrieval (\%, $224$ Pairs, $K{=}128$, Raw Cosine)}
\label{tab:scannetpp}
\centering
\footnotesize
\setlength{\tabcolsep}{1.6pt}
\renewcommand{\arraystretch}{1.05}
\begin{tabular*}{\columnwidth}{@{\extracolsep{\fill}}lccccc@{}}
\toprule
\textsc{Method} ($\mathrm{cond}$) & $<0.5\,\mathrm{m}$ & $<0.25$ & \textsc{Med} & \textsc{OOD} & \textsc{X-Rm} \\
\midrule
Same-Model Oracle & 79.7 & 55.3 & 0.17 & 8.9 & 76.9 \\
\midrule
\textsc{Global-SO} ($1.0$) & 68.9 & 43.6 & 0.23 & 7.0 & 22.2 \\
$\mathrm{I0T}_{\mathrm{post}}$~\cite{an2025i0t} & 76.7 & 49.9 & 0.17 & 8.2 & \textbf{26.4} \\
Global Ridge Affine & 75.2 & 49.8 & 0.19 & 7.8 & \underline{24.7} \\
Whitened CCA~\cite{hotelling1936cca} & \textbf{81.9} & 54.0 & \textbf{0.15} & \underline{9.0} & 24.0 \\
Local Affine ($5.9\mathrm{k}$)$^*$ & 80.1 & \underline{55.6} & 0.17 & 8.9 & 23.4 \\
\textsc{Latent-SO} ($1.0$)$^*$ & 75.1 & 50.1 & 0.19 & 7.7 & 21.3 \\
\textbf{\textsc{Latent-PG} ($5.0$)}$^*$ & \underline{81.4} & \textbf{56.2} & \underline{0.16} & \textbf{9.1} & 24.5 \\
\midrule
+ Ind-CSLS ($k{=}10$)$^\dagger$ & 82.6 & -- & -- & -- & -- \\
+ Boot.\ Alg.~\ref{alg:fgw} ($0$ pairs)$^\ddagger$ & -- & -- & -- & -- & 46.4 \\
\bottomrule
\end{tabular*}
\\[2pt]
\raggedright\scriptsize Bold/underline rank zero-target baselines (rows~2--8). Forward thresholds pair $<0.5/0.25\,\mathrm{m}$ with $20^\circ/10^\circ$. $^*$Matched $M{=}24, c_\sigma{=}0.50, \lambda_d{=}0.05$. $^\dagger$\textsc{Latent-PG}+CSLS (CCA $83.0\%$). $^\ddagger$Unpaired DB ($35.4\%$ disjoint pool, Table~\ref{tab:sparse_ext}, extended baselines in Table~S9a).
\end{table}

\subsection{Analytic Scaling and Foundation-Model Curvature}
\label{sec:exp_analytic}

\begin{figure*}[t]
\centering
\includegraphics{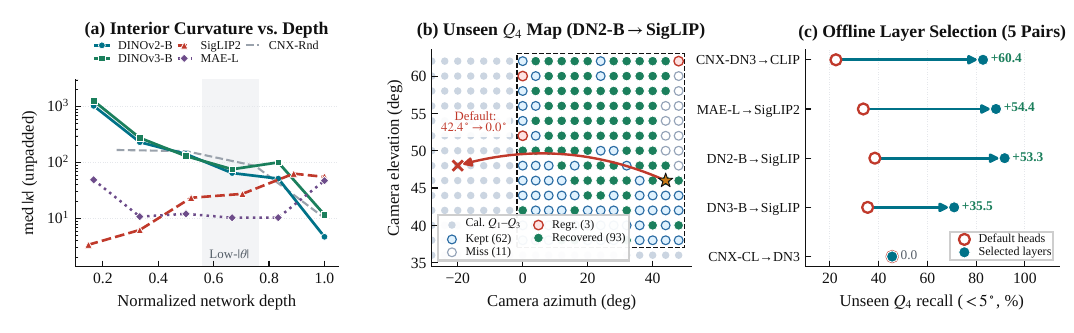}
\caption{Depthwise curvature and test-free layer selection ($Q_1$--$Q_3$ train $\to 169$ unseen $Q_4$ views, unified $K{=}16$ ResMLP). \textbf{(a)} Pre-LN block $\mathrm{med}\,|\kappa|$ separates objectives: SSL ViTs expand area ($96{\times}$) and flatten $|\kappa|$, whereas SigLIP2 contracts ($3.3{\times}$) and amplifies $|\kappa|$ ($16.6{\times}$) and MAE-L exhibits renewed curvature at L24. \textbf{(b)} Zoomed $Q_4$ map on DINOv2-B$\to$SigLIP: selecting low-holonomy intermediate layers recovers $93/169$ views ($38.5\%{\to}91.7\%$). \textbf{(c)} Offline layer selection improves $<5^\circ$ $Q_4$ recall on $4/5$ pairs ($+35.5$ to $+60.4\text{ pp}$) without test-view access (Table~S2d--e).}
\label{fig:breadth}
\end{figure*}

\para{Analytic Controls and Boundary Cropping.}
On analytic manifolds, we verify every geometric regime and exponent of Theorem~\ref{thm:curvature} ($R^2 \ge 0.9997$), while truncated Gaussian smoothing ($\sigma{=}1.25, l_w{=}4$) and $m{=}4$ border cropping eliminate ViT reflection flips ($0.0\%$) and padding bias (Fig.~\ref{fig:scaling}a--b, Table~S2a--b,d). Congruent surfaces yield zero error, uniform affine stretch attains zero error under a global affine map, and developable cylinders are recovered by an MLP ($0.022$). Sweeping $|\kappa| \in [0.1, 2.0]$ recovers slopes of $+0.97$ ($|\theta|$), $+1.01$ (geodesic distortion), $-0.51$ ($L_c^{\mathrm{rel}}$), and $-0.28$ ($L_c^{\mathrm{abs}}$). In $3$D, $S^3(\kappa)$ follows $\kappa^2$ commutator scaling and the unit $2$-sphere recovers $\mathrm{med}\,|\kappa|{=}1.0074$. On ViTs, pairwise raw differences ($\sigma{=}0$, $22{\times}22$) induce $5.4\%\text{--}28.1\%$ reflection flips ($\det\Hcal{<}0$, vs.\ $29.7\%$ single-model SigLIP2 in Fig.~\ref{fig:holonomy_aliasing}b), removed by smoothing (Stokes $r{=}1.000000$), while $m{=}4$ cropping replaces the $-18.32\,\mathrm{rad}$ noise bias with $+0.33\,\mathrm{rad}$ ($48.5\%$ negative).

\para{Foundation-Model Disentanglement and Confounders.}
To test Claim~\textbf{C1} without boundary bias, we divide the $25{\times}25$ S1 Courtyard sphere and $21{\times}21$ S2 Courtyard plane into four spatial quadrants ($Q_1$--$Q_3$ train, unseen $Q_4$ test) and evaluate $n{=}92$ pairs ($66$ cross-model together with $26$ same-model depth, normal, and relit perturbations) on $m{=}4$ cropped interior cells using calibration-only PCA ($K{=}16$), QAP permutations ($5{,}000$ draws), and Owen pigeonhole $95\%$ CIs~\cite{owen2007pigeonhole}. First-order metric mismatch explains \textsc{Global-SO} error ($R^2_{\mathrm{met}}{=}0.696$), yet accounts for little unseen-$Q_4$ ResMLP error ($0.058$) or checkerboard coherence radius $L_c$ ($0.034$). Adding interior holonomy $\mathrm{mean}\,|\theta_{\mathrm{rel}}|$ increases variance explained by ${+}\Delta R^2{=}{+}0.355$ ($p_{\mathrm{QAP}}{=}0.0002$) on ResMLP OOD error, $+0.326$ on Affine OOD error, and $+0.519$ ($\rho{=}{-}0.809$) on $L_c$ (pure cross-model $n{=}66$: $+0.288$ and $+0.588$, both $p_{\mathrm{QAP}} \le 0.0028$, Fig.~\ref{fig:scaling}c, Table~S2c).

Because unsigned holonomy acts partly as a roughness proxy coupled to spectral tails, we audit five spectral covariates in Table~S2c (metric stretch, $16$-D/$64$-D unexplained PCA variance, RankMe, and high-frequency energy). Pairwise holonomy tracks single-model roughness sums ($\rho > 0.91$), so those five covariates explain $R^2 \approx 0.78\text{--}0.81$ of $L_c$ and $0.40\text{--}0.49$ of ResMLP OOD error. Controlling for all five, holonomy retains partial correlation on Affine OOD error ($p < 0.01$, $n{=}92$ and $n{=}66$) and rank-partial $L_c$ ($\rho{=}{-}0.480, p_{\mathrm{QAP}}{=}0.0002$ on $n{=}92$, and $\rho{=}{-}0.359, p_{\mathrm{QAP}}{=}0.0038$ on $n{=}66$), while ResMLP stays marginal ($p \ge 0.08$). Still, interior holonomy transfers OOD rankings across all six cross-scene PBR directions far better than metric stretch ($\rho{=}{+}0.45\text{--}0.48$ vs.\ $+0.12\text{--}0.17$, Table~S3).

\subsection{Depthwise Curvature and Layer Selection}
\label{sec:exp_depth}

\begin{table*}[t]
\caption{Outdoor Multi-Sensor Track Ensembles ($156$ Pairs, R@1 $<10\,\mathrm{m}$ \%$\uparrow$) and $1$-Core CPU Latency ($N{=}1{,}300, K{=}128$)}
\label{tab:stress}
\centering
\footnotesize
\setlength{\tabcolsep}{2.2pt}
\renewcommand{\arraystretch}{0.98}
\begin{tabular*}{\textwidth}{@{\extracolsep{\fill}}lcccccccr@{}}
\toprule
& \multicolumn{7}{c}{\textsc{Coordinate-Free Methods ($0\%$ Target Coordinates)}} & \multicolumn{1}{c}{\textsc{Oracle}} \\
\cmidrule(lr){2-8}\cmidrule(lr){9-9}
\textsc{Benchmark Track (Pairs)} & \textsc{Global-SO} & \textsc{Ridge Aff.} & \textsc{RelRep}~\cite{moschella2023relative} & \textsc{RBF KRR} & \textsc{ResMLP} & \textsc{Latent-SO}$^*$ & \textsc{Latent-PG}$^*$ & \textsc{Coord-SO} \\
\midrule
Campus $5{\times}5$ Models (20)$^\dagger$ & 91.0 & 91.4 & 50.2 & 95.9 & \underline{96.8} & 95.8 & \textbf{98.6} & 98.1 \\
Campus $3$D $\to$ RGB (30)$^\ddagger$ & 84.9 & 82.1 & 33.7 & 96.6 & 95.7 & \underline{97.1} & \textbf{98.1} & 97.8 \\
Campus RGB $\to$ $3$D (30)$^\ddagger$ & 76.1 & 87.1 & 22.3 & \underline{95.7} & \textbf{96.0} & 87.6 & 94.4 & 91.8 \\
Campus Event $\to$ RGB (10) & 79.0 & 75.3 & 31.2 & 88.0 & 87.5 & \textbf{88.5} & \underline{88.2} & 88.3 \\
HeLiPR Cross-$3$D LiDAR (8) & 74.6 & 69.1 & 23.5 & 94.1 & \underline{95.0} & \underline{95.0} & \textbf{99.1} & 98.5 \\
City VPR $\to$ $3$D (18)$^\ddagger$ & 70.8 & 64.2 & 20.6 & 89.0 & \underline{89.6} & 88.7 & \textbf{90.4} & 90.4 \\
City Cross-VPR (2) & 89.6 & 88.6 & 70.5 & 89.7 & 89.4 & \underline{90.0} & \textbf{90.4} & 90.5 \\
Night $3$D $\to$ Day VPR (18)$^\ddagger$ & 95.1 & 95.9 & 61.0 & \textbf{98.7} & \underline{98.6} & 96.3 & 97.2 & 97.4 \\
Night VPR $\to$ Day $3$D (18)$^\ddagger$ & 47.5 & 30.4 & 15.8 & 33.4 & 28.4 & \underline{52.1} & \textbf{56.0} & 53.7 \\
Night VPR $\to$ Day CosPlace (2) & 58.6 & 52.1 & 35.2 & 53.1 & 46.2 & \underline{60.1} & \textbf{61.4} & 63.3 \\
\midrule
Offline fit ($\mathrm{s/pair}$)$\downarrow$ & 0.004 & \textbf{0.002} & \textbf{0.002} & 0.046 & 0.286 (GPU) & 0.355 & 0.508 & 0.394 \\
Online lookup ($\mathrm{ms/q}$)$\downarrow$ & \textbf{0.016} & 0.027 & 0.042 & 0.069 & 0.168 & \underline{0.019} & \underline{0.019} & 0.019 \\
\bottomrule
\addlinespace[2pt]
\multicolumn{9}{@{}p{0.98\textwidth}@{}}{\scriptsize Bold/underline rank coordinate-free cols.~2--8 (\textsc{Coord-SO (Oracle)} uses target coordinates). $^*$\textsc{Latent-SO}: $c_\sigma{=}0.75, \lambda_d{=}0$, \textsc{Latent-PG}: $c_\sigma{=}0.50, \lambda_d{=}0.05$. $^\dagger$Campus $5{\times}5$ $1$-pair mean rises $82.7\%$ (\textsc{Latent-SO}) to $\mathbf{90.3\%}$ (\textsc{Latent-PG}, $\mathrm{cond}{=}4.9$). $^\ddagger$``$3$D'' ensembles $2$ MinkLoc3Dv2 $+ 4$ Range-ViTs (Supp.~S2.1).}
\end{tabular*}
\end{table*}

\begin{figure*}[b]
\centering
\includegraphics{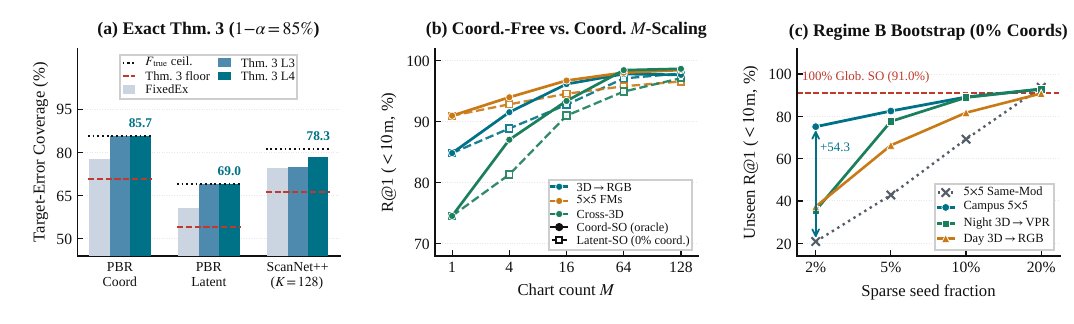}
\caption{Split-conformal sizing, coordinate-free scaling, and Sinkhorn-EM/FGW bootstrapping. \textbf{(a)} Theorem~\ref{thm:conformal} ($1{-}\alpha{=}85\%$, monotone envelope, $M_{\max}$-fallback) on PBR \textsc{Coord-SO}, PBR \textsc{Latent-SO}, and ScanNet++ \textsc{Latent-SO}: \textsc{L4} improves over \textsc{FixedEx} ($+8.0, +8.4, +3.8\text{ pp}$) and halves ScanNet++ charts relative to \textsc{Target 5-Fold CV} ($12.1$ vs.\ $23.5$). \textbf{(b)} Outdoor $M$-scaling closely tracks \textsc{Coord-SO (Oracle)}. \textbf{(c)} Two-regime Sinkhorn-EM/FGW (Algorithm~\ref{alg:fgw}) surpasses sparse same-modality ceilings ($+54.3\text{ pp}$ at $2\%$).}
\label{fig:conformal_fgw}
\end{figure*}

Having established that intrinsic curvature discrepancy limits single-rotation coherence, we examine how pretraining objectives shape curvature across network depth and whether selecting flatter intermediate blocks restores cross-objective alignment without test views (Fig.~\ref{fig:breadth}, Table~S2d--e). On $14{\times}14$ interior cells, noise controls stay near zero flux, random networks remain positive, and pretrained FMs exhibit mixed curvature signs ($-1.50$ to $+0.75\,\mathrm{rad}$), ruling out a universal negative bias. Self-supervised ViTs expand feature-surface area and flatten curvature across pre-LN blocks: DINOv2-B expands area $96{\times}$ while reducing $\mathrm{med}\,|\kappa|$ from $1{,}034$ (L2) to $4.73$, and DINOv3 ConvNeXt-L spans $2.2{\times}$ the area of CLIP at lower curvature ($6.93$ vs.\ $10.76$). By contrast, contrastive and masked models contract surface area and curve sharply near final heads, where SigLIP2 shrinks $3.3{\times}$ as $\mathrm{med}\,|\kappa|$ increases $16.6{\times}$ ($56.74$) and MAE-L rises $4.6{\times}$ at L24 (post-LN in Table~S2d). Selecting layers $(l_{\Acal}^*, l_{\Bcal}^*)$ that minimize mean unsigned $Q_1$--$Q_3$ holonomy lifts unseen-$Q_4$ ($<5^\circ$, $K{=}16$ ResMLP) recall by $+35.5\text{ to }{+}60.4\text{ pp}$ across $4/5$ pairs without degrading the fifth (ConvNeXt-DN3$\to$CLIP $22.5\%{\to}82.8\%$, DINOv2-B$\to$SigLIP $38.5\%{\to}91.7\%$, Fig.~\ref{fig:breadth}b--c).

\subsection{Split-Conformal Sizing and Indoor 6-DoF Retrieval}
\label{sec:exp_vision}

Moving from controlled probe grids to handheld $6$-DoF scenes raises two practical deployment questions: how to set the chart budget $M$ without target cross-validation, and how polar-geodesic regularization behaves under real indoor viewpoint change. Across $3$-way splits at target coverage $1{-}\alpha{=}85\%$ (Fig.~\ref{fig:conformal_fgw}a, Table~S4), zero-target holonomy (\textsc{L1}) misses baseline offsets and matches \textsc{FixedEx}, whereas offset (\textsc{L3}) and slope (\textsc{L4}) probes cover $100\%$ of feasible PBR deployments ($+8.0\text{ to }{+}10.5\text{ pp}$). On ScanNet++, \textsc{L4} achieves $78.3\%$ empirical coverage ($96.3\%$ of feasibility) using $12.1$ charts, nearly halving \textsc{Target 5-Fold CV} ($23.5$ charts), while sequential SLAM prefixes violate exchangeability (Table~S4).

Under real $6$-DoF viewpoint change within ScanNet++ rooms ($224$ pairs, Table~\ref{tab:scannetpp}), \textsc{Latent-PG} reduces conditioning over $1{,}100{\times}$ vs.\ Local Affine ($5.0$ vs.\ $5{,}910$) and improves recall $+6.3\text{ pp}$ over \textsc{Latent-SO} ($81.4\%$ vs.\ $75.1\%$). While Whitened CCA leads at coarse $<0.5\,\mathrm{m}$ recall ($81.9\%$) inside compact $300$-frame rooms, \textsc{Latent-PG} surpasses the Same-Model Oracle ($79.7\%$) and ResMLP ($79.8\%$), leads at strict $<0.25\,\mathrm{m}$, median forward angle ($7.9^\circ$, Table~S9a), and OOD generalization, outperforms CCA, $\mathrm{I0T}_{\mathrm{post}}$, \textsc{Latent-SO}, and query ResMLP on all $10$ outdoor routes (Tables~\ref{tab:ablation_cca_so}a, S9d), and reaches $82.6\%$ with inductive CSLS. Across unseen rooms, static adapters fall to $21\%\text{--}26\%$, whereas Algorithm~\ref{alg:fgw} lifts recall to $35.4\%$ on disjoint pools and $46.4\%$ on unpaired databases.

\subsection{Outdoor Multi-Sensor Alignment and Bootstrapping}
\label{sec:exp_multisensor}
\label{sec:exp_fgw}

To test whether these gains hold beyond indoor rooms, we evaluate multi-kilometer outdoor trajectories spanning RGB, $3$D LiDAR, and event sensors (Table~\ref{tab:stress}, Fig.~\ref{fig:conformal_fgw}b). Across $10$ outdoor tracks ($156$ pairs), \textsc{Latent-PG} ($c_\sigma{=}0.50$) matches or surpasses coordinate-oracle \textsc{Coord-SO} on $6/10$ tracks ($98.6\%$ Campus $5{\times}5$, $99.1\%$ HeLiPR, $56.0\%$ Night VPR$\to$Day $3$D) at $0.019\,\mathrm{ms/q}$ ($8.8{\times}$ faster than ResMLP). Under nocturnal shift on Night VPR$\to$Day $3$D and CosPlace, \textsc{Latent-PG} leads query-side $A{\to}B$ ResMLP by $+15.2\text{ to }{+}27.6\text{ pp}$ in Table~\ref{tab:stress}, because daytime ResMLP weights distort shifted query norms ($19.3\%$ single-pair recall vs.\ $46.3\%$ for \textsc{Latent-PG}, Table~S9d), while \textsc{Latent-PG} also outperforms direction-matched \textsc{DB-MLP} ($B{\to}A$) on $9/10$ tracks (Table~\ref{tab:ablation_cca_so}a). The directional gap between $3$D$\to$RGB ($98.1\%$) and RGB$\to$$3$D ($94.4\%$) stems from yaw-invariant $3$D aliasing analyzed in Section~\ref{sec:exp_ablations}.

\begin{table*}[t]
\caption{Unpaired and Few-Shot Bootstrapping (Algorithm~\ref{alg:fgw}, \textsc{Latent-SO}) on Unseen Queries (R@1 \%)}
\label{tab:sparse_ext}
\centering
\footnotesize
\setlength{\tabcolsep}{3.0pt}
\renewcommand{\arraystretch}{0.98}
\begin{tabular*}{\textwidth}{@{\extracolsep{\fill}}lccccc@{\hspace{12pt}}c@{}}
\toprule
\multicolumn{7}{@{}l}{\emph{(a) Regime~A: Zero Target-Domain Pairs ($0$ East / $0$ Target-Room Pairs, Source Prior + Unpaired Pool)}} \\
\cmidrule(lr){2-6}\cmidrule(lr){7-7}
\textsc{Zero-Pair Transfer Benchmark} & \textsc{Coord-SO}$^\dagger$ & \textsc{Source Prior} & \textsc{Source Local} & \textsc{Boot.\ ($M{=}1$)} & \textsc{Boot.\ Atlas} & \textsc{Gain vs.\ Prior} \\
\midrule
Campus $5{\times}5$ West $\to$ East ($>15\,\mathrm{m}$)$^\ddagger$ & 3.3 & 35.6 & 32.0 & \underline{73.8} & \textbf{81.3} & $+45.7$ \\
Campus $3$D $\to$ RGB West $\to$ East$^\ddagger$ & 0.2 & 10.7 & 4.6 & \underline{30.9} & \textbf{33.2} & $+22.4$ \\
Night $3$D $\to$ Day VPR West $\to$ East$^\ddagger$ & 0.0 & 0.3 & 0.0 & \underline{18.9} & \textbf{22.5} & $+22.2$ \\
ScanNet++ Cross-Room (disjoint, $224$)$^*$ & N/A & 31.3 & 20.7 & \textbf{36.4} & \underline{35.4} & $+4.1$ \\
ScanNet++ Cross-Room (unpaired DB, $224$)$^*$ & N/A & 31.8 & 20.7 & \underline{45.7} & \textbf{46.4} & $+14.5$ \\
\bottomrule
\end{tabular*}

\vspace{2.5pt}
\begin{tabular*}{\textwidth}{@{\extracolsep{\fill}}lccccc@{\hspace{12pt}}c@{}}
\toprule
\multicolumn{7}{@{}l}{\emph{(b) Regime~B: Inductive Sparse Target Seeds ($2\text{--}20\%$) + Disjoint Unpaired Pool $\to 100\%$ Legacy DB}} \\
\cmidrule(lr){2-6}\cmidrule(lr){7-7}
\textsc{Track (Seed Ratio, $N_{\mathrm{seed}}$)} & \textsc{Sparse Same-Mod.} & \textsc{Seed Global} & \textsc{Seed Local} & \textsc{Boot.\ ($M{=}1$)} & \textsc{Boot.\ Atlas} & \textsc{$100\%$ Paired UB} \\
\midrule
Campus $5{\times}5$ ($2\%$, $27$) & 20.8 & 22.6 & 23.1 & \underline{65.1} & \textbf{75.1} & 95.8 \\
Campus $5{\times}5$ ($10\%$, $134$) & 69.2 & 72.3 & 70.4 & \underline{80.0} & \textbf{89.1} & 95.8 \\
Campus $3$D $\to$ RGB ($5\%$, $67$) & 42.0 & 46.8 & 47.0 & \underline{59.5} & \textbf{66.3} & 97.1 \\
Night $3$D $\to$ Day VPR ($5\%$, $67$) & 40.9 & 44.8 & 44.4 & \underline{69.9} & \textbf{77.6} & 96.3 \\
HeLiPR Cross-$3$D ($20\%$, $91$) & 43.0 & 49.8 & 50.0 & \underline{54.2} & \textbf{63.8} & 95.0 \\
ScanNet++ $6$-DoF ($10\%$, $30$) & -- & 36.4 & 35.6 & \underline{56.0} & \textbf{58.8} & 75.3 \\
\bottomrule
\addlinespace[2pt]
\multicolumn{7}{@{}p{0.98\textwidth}@{}}{\scriptsize $^\dagger$West-only PCA \textsc{Coord-SO} ($M{=}4$), while \textsc{Prior}/\textsc{Boot.} use unimodal West+East PCA. $^\ddagger$Uses $668$ West pairs ($0$ East pairs). $^*$Room-centered prior ($22.0\%$ / $22.2\%$ uncentered), and matched-PCA West$\to$East DINOv2-L$\to$v3-L reaches $\mathbf{93.0\%}$ (\textsc{Lat-SO}) and $\mathbf{95.4\%}$ (\textsc{Lat-PG}, Tables~S8b, S8d). Gains pre-date $0.1\text{ pp}$ rounding.}
\end{tabular*}
\end{table*}

Without dense target pairs (Table~\ref{tab:sparse_ext}, Table~S9b, Fig.~\ref{fig:conformal_fgw}c), Sinkhorn-EM/FGW bootstrapping (Algorithm~\ref{alg:fgw}) surpasses sparse same-modality ceilings in $9/10$ outdoor Regime~B settings ($+54.3\text{ pp}$ at $2\%$ seeds on Campus $5{\times}5$). Zero-pair Regime~A lifts Campus $5{\times}5$ transfer from West to East to $81.3\%$ ($+45.7\text{ pp}$), whereas scene-dependent cross-modal priors start at $0.3\%\text{--}10.7\%$ and cap recovery at $22.5\%\text{--}33.2\%$ until $5\%$ seeds restore $66.3\%\text{--}77.6\%$. Across unseen ScanNet++ rooms, room-mean centering adds $+9.3\text{ to }{+}9.6\text{ pp}$, $M{=}1$ Sinkhorn-EM adds $+5.1\text{ to }{+}13.8\text{ pp}$, and $M{=}24$ reaches $46.4\%$ on unpaired databases ($M{=}1$ leads on noisier disjoint pools).

Stress tests on West$\to$East DINOv2-L$\to$DINOv3-L (Regime~A) and $5\%$ Campus $3$D$\to$DINOv3-L (Regime~B, Table~S8b,d) explain this behavior. Cosine Sinkhorn-EM drives alignment even without FGW coupling ($\gamma_{\mathrm{gw}}{=}0.00$: $92.2\%$ Regime~A, $53.0\%$ Regime~B), while FGW coupling raises Regime~A to $93.0\%$ ($93.5\%$ at $0.15$) with a $3.1\text{ pp}$ Regime~B trade-off. Using Proposition~\ref{prop:polargeo} polar-midpoint M-steps (\textsc{Latent-PG}) raises Regime~A to $\mathbf{95.4\%}$ and Regime~B to $\mathbf{59.9\%}$ ($+10.0\text{ pp}$). Under incomplete coverage, balanced Sinkhorn holds $91.2\%$ and $76.3\%$ recall at $85\%$ and $70\%$ contiguous overlap where unbalanced Sinkhorn collapses ($1.0\%\text{--}4.4\%$), and unlabeled $(\mathrm{MutualNN}, \mathrm{GW}_r)$ cleanly separates converged transfers ($44.6\%, 0.913$ at $93.3\%$) from collapsed runs ($22.7\%\text{--}23.8\%, 0.606\text{--}0.672$ below $10\%$).

\subsection{Canonical-Hub Fusion and Observation Null-Spaces}
\label{sec:exp_starhub}
\label{sec:exp_handcrafted}
\label{sec:exp_nullspace}

\begin{figure*}[b]
\centering
\includegraphics{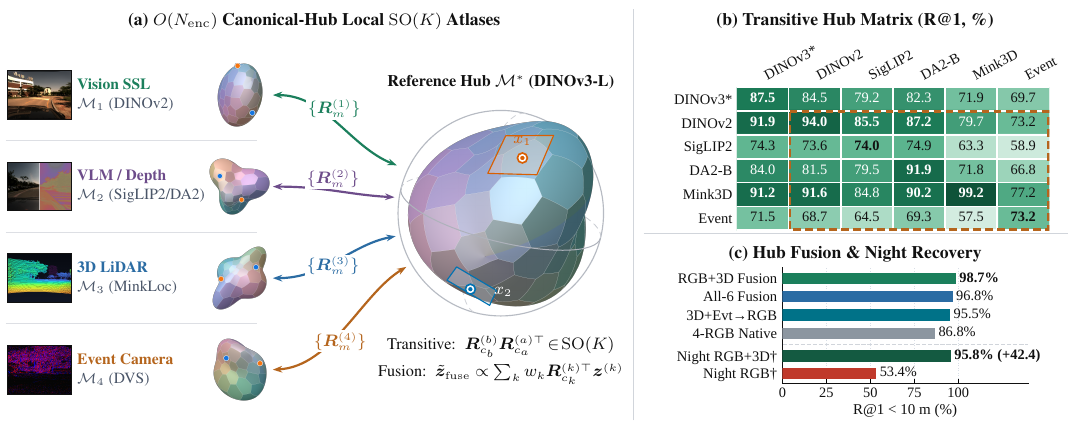}
\caption{$O(N_{\mathrm{enc}})$ Canonical-Hub transitivity and fusion (ViViD-Campus, $6$-modality split, $M{=}64, K{=}128$). \textbf{(a)} Non-hub encoders anchor onto one frozen hub $\mathcal{M}^*$ (DINOv3-L) via $N_{\mathrm{enc}}{-}1$ atlases. \textbf{(b)} Complete $6{\times}6$ transitive hub R@1 ($<10\,\mathrm{m}$, \%, \textsc{Latent-SO}, $c_\sigma{=}0.75$, dashed orange box marks zero direct pairs). \textbf{(c)} Daytime hub fusion on DINOv3-L and sharpness-weighted Night RGB+$3$D recovery ($^\dagger$) on daytime MegaLoc hub ($0\%$ night calibration).}
\label{fig:mm_fusion}
\end{figure*}

\begin{table*}[t]
\caption{Handcrafted Alignment and Nighttime Null-Space Audit on ViViD-Campus ($K{=}128, M{=}64$, R@1 $<10\,\mathrm{m}$ \%)}
\label{tab:handcrafted_nullspace}
\centering
\footnotesize
\setlength{\tabcolsep}{3.0pt}
\renewcommand{\arraystretch}{1.00}
\begin{tabular*}{\textwidth}{@{\extracolsep{\fill}}lcccc@{\hspace{12pt}}cc@{}}
\toprule
\multicolumn{7}{@{}l}{\emph{(a) Handcrafted $\leftrightarrow$ Frozen Deep Models ($c_\sigma{=}0.50, \lambda_d{=}0.05$, Bold/Underline Rank Coordinate-Free Methods)}} \\
\cmidrule(lr){2-5}\cmidrule(lr){6-7}
\textsc{Route} & \textsc{Global-SO} & \textsc{ResMLP} & \textsc{Latent-SO} & \textsc{Latent-PG} & \textsc{Coord-SO (Oracle)} & \textsc{PG $\mathrm{cond}$} \\
\midrule
SC-FFT $\to$ DINOv3-L & 61.3 & \underline{96.0} & 95.7 & \textbf{99.6} & 96.2 & 7.2 \\
SC-FFT $\to$ MinkLoc3Dv2 & 71.2 & \underline{98.6} & 98.2 & \textbf{99.6} & 99.9 & 6.3 \\
SC-Raw $\to$ DINOv3-L & 89.2 & 97.9 & \underline{99.9} & \textbf{100.0} & 100.0 & 5.4 \\
HOG-Color $\to$ DINOv3-L & 43.9 & \underline{71.4} & 61.0 & \textbf{72.3} & 63.6 & 4.8 \\
HOG-Color $\to$ MinkLoc3Dv2 & 39.3 & \underline{67.9} & 63.8 & \textbf{70.5} & 70.9 & 5.8 \\
M2DP $\to$ DINOv3-L & 22.8 & \textbf{84.9} & 61.0 & \underline{84.0} & 64.9 & 11.6 \\
\bottomrule
\end{tabular*}

\vspace{2.5pt}
\begin{tabular*}{\textwidth}{@{\extracolsep{\fill}}llcc@{\hspace{10pt}}c@{\hspace{10pt}}cc@{}}
\toprule
\multicolumn{7}{@{}l}{\emph{(b) Nighttime Illumination Shift, Memorization, and Observation Null-Spaces (Night Query $\to$ Day DB)}} \\
 & & \multicolumn{2}{c}{\textsc{$0\%$ Night Loop ($N_q{=}1{,}334$)}} & \multicolumn{1}{c}{\textsc{Memorized}} & \multicolumn{2}{c}{\textsc{Disjoint OOD W$\to$E ($n_q{=}316$)}} \\
\cmidrule(lr){3-4}\cmidrule(lr){5-5}\cmidrule(lr){6-7}
\textsc{Night Query $\to$ Day DB} & \textsc{Sensor / Input} & \textsc{Day Global-SO} & \textsc{Day Lat-SO} & \textsc{Int.\ 50\% MLP} & \textsc{W$\to$E MLP} & \textsc{W$\to$E Lat-PG} \\
\midrule
Night HOG $\to$ Day $3$D & Raw RGB & 3.6 & \textbf{4.9} & 52.8 & \textbf{1.6} & 0.0 \\
Night DINOv3-L $\to$ Day $3$D & Raw RGB & 17.0 & \textbf{24.2} & 93.0 & \textbf{8.9} & 2.8 \\
Night DINOv3-L $\to$ Day $3$D & CLAHE RGB & 16.3 & \textbf{25.1} & 91.5 & \textbf{8.2} & 2.2 \\
Night MegaLoc $\to$ Day $3$D & Raw RGB & 30.2 & \textbf{38.8} & 84.5 & 4.7 & \textbf{35.4} \\
Night MegaLoc $\to$ Day $3$D & CLAHE RGB & 24.4 & \textbf{33.1} & 78.8 & 4.7 & \textbf{24.1} \\
Night SC-FFT $\to$ Day VPR & \textbf{Active $3$D} & 86.2 & \textbf{94.8} & 100.0 & \textbf{100.0} & 99.7 \\
Night MinkLoc $\to$ Day VPR & \textbf{Active $3$D} & 89.7 & \textbf{93.9} & 99.7 & 91.5 & \textbf{94.9} \\
\bottomrule
\addlinespace[2pt]
\multicolumn{7}{@{}p{0.98\textwidth}@{}}{\scriptsize Canonical-Hub \textsc{SC$\to$Mink/DN2} reaches $98.9\% / 99.3\%$ Fwd ($97.8\% / 98.4\%$ Inv), and HOG Loc.\ Aff.\ scores $64.4/64.6\%$ ($\mathrm{cond}{>}2{,}000$). East-Odd counterfactuals use Day~1 + Night-West pairs vs.\ Table~\ref{tab:sparse_ext}a ($0$ East pairs), and extended baselines appear in Tables~S6 and~S9c.}
\end{tabular*}
\end{table*}

\begin{figure*}[b]
\centering
\includegraphics{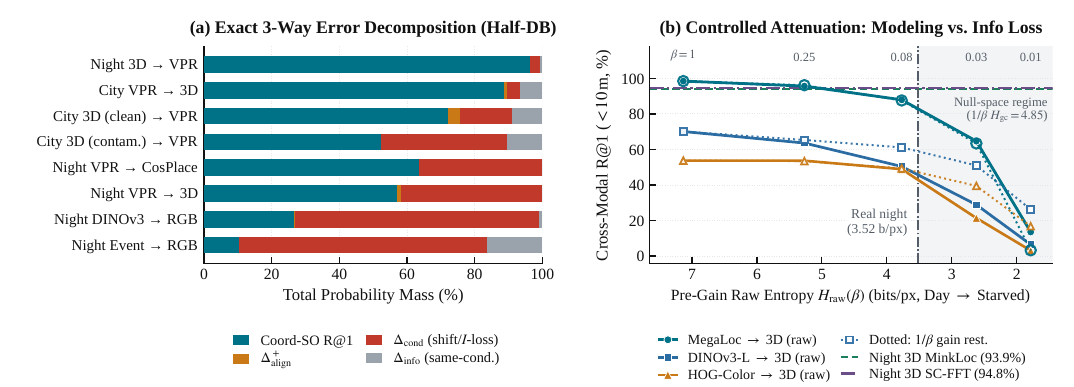}
\caption{Disentangling alignment error, modeling limits, and physical signal loss. \textbf{(a)} Half-DB $3$-way decomposition across $8$ outdoor scenarios (\textsc{Coord-SO}, Table~S5) bounds $|\Delta_{\mathrm{align}}| \le 2.0\text{ pp}$ on all five Campus tracks and City VPR$\to$$3$D. \textbf{(b)} Day~2 attenuation ($\beta{\in}\{1.00{\to}0.01\}$, $8$-bit quantized with read noise, Table~S8e): $1/\beta$ gain (dotted) restores $\beta{\in}\{0.08, 0.03\}$, yet vision tiers collapse at $\beta{=}0.01$ despite $4.85\text{ bits/px}$ noise, whereas Night $3$D holds.}
\label{fig:decomp_atten}
\end{figure*}

\para{Canonical-Hub Transitivity and Handcrafted Descriptors.}
Calibrating five sensors onto a frozen DINOv3-L hub confirms $O(N_{\mathrm{enc}})$ transitivity without direct inter-sensor pairs (Corollary~\ref{cor:universal}, Fig.~\ref{fig:mm_fusion}b--c): MinkLoc3Dv2$\to$DINOv2-L reaches $91.6\%$ (\textsc{Latent-SO}, $98.1\%$ \textsc{PG}), and sharpness fusion attains $98.7\%$ (RGB+$3$D) and $95.5\%$ (($3$D+Event)$\to$$4$-RGB). Handcrafted descriptors follow the same local laws (Table~\ref{tab:handcrafted_nullspace}a): \textsc{Latent-PG} achieves $99.6\%\text{--}100.0\%$ on Scan Context, $98.9\% / 99.3\%$ zero-pair hub transfer onto MinkLoc3Dv2 / DINOv2-L ($97.8\% / 98.4\%$ inverse), leads HOG-Color, and lifts M2DP from $61.0\%$ to $84.0\%$. On ViViD-City opposite headings (Table~S6), range ViTs degrade to $5.2\%\text{--}12.0\%$ while $3$D MinkLoc3Dv2 and Scan Context hold $76.4\%\text{--}92.1\%$, whereas on Campus Event$\to$RGB, Event HOG ($82.3\%$) and MegaLoc ($89.9\%$) lead Event FMs.

\para{Nighttime Shift, Memorization, and Physical Null-Spaces.}
Nocturnal audits against a daytime map separate encoder deficits from sensing null-spaces (Table~\ref{tab:handcrafted_nullspace}b, Fig.~\ref{fig:decomp_atten}, and query $q{=}834$ in Fig.~S1). Night RGB retains $92.6\%\text{--}95.2\%$ same-night recall (Table~S7), and MegaLoc outperforms DINOv3-L ($38.8\%$ vs.\ $24.2\%$, \textsc{Latent-SO}), while CLAHE inflates entropy ($3.52{\to}3.69\text{ b/px}$) and lowers MegaLoc to $33.1\%$. Interleaved $50\%$ night anchors inflate ResMLP to $93.0\%$ via streetlight memorization (Remark~\ref{rem:memorization}) before collapsing to $8.9\%$ ($4.7\%$ MegaLoc) on disjoint Night-East streets (W$\to$E), while Night $3$D exceeds $94\%$. Controlled Day~2 dimming ($\beta \in [1.00, 0.01]$, Fig.~\ref{fig:decomp_atten}b, Table~S8e) confirms this floor: $1/\beta$ gain restores $\beta{=}0.03$, yet vision tiers decline by $37\text{--}95\text{ pp}$ at $\beta{=}0.01$ under noise ($4.85\text{ b/px}$). Half-DB decomposition bounds $|\Delta_{\mathrm{align}}| \le 2.0\text{ pp}$ on all five Campus routes and City VPR$\to$$3$D (Fig.~\ref{fig:decomp_atten}a, Table~S5), isolating physical signal loss that~\eqref{eq:sharpness_weight} overcomes ($0.824$ Night-$3$D weight, $95.8\%$ MegaLoc recall, $+42.4\text{ pp}$, Fig.~\ref{fig:mm_fusion}c).

\subsection{Conditioning, Inversion, and 2D City-Grid Audits}
\label{sec:exp_ablations}

Having verified recall, we next audit numerical conditioning, bidirectional hub inversion, and off-route outliers under Proposition~\ref{prop:polargeo} (Table~\ref{tab:ablation_cca_so}, Table~S8).

\begin{table*}[t]
\caption{Conditioning Parity, Canonical-Hub Inversion, and $2$D City-Grid Null-Space Outlier Suppression ($M{=}64, c_\sigma{=}0.50, \lambda_d{=}0.05$)}
\label{tab:ablation_cca_so}
\centering
\footnotesize
\setlength{\tabcolsep}{2.2pt}
\renewcommand{\arraystretch}{0.98}
\begin{tabular*}{\textwidth}{@{\extracolsep{\fill}}lccccccc@{\hspace{10pt}}c@{}}
\toprule
\multicolumn{9}{@{}l}{\emph{(a) Single-pair parity across $10$ route-level outdoor benchmarks ($K{=}128$, R@1 $<10\,\mathrm{m}$ \%; bold/underline rank zero-target raw cosine)}} \\
& \multicolumn{7}{c}{\textsc{Raw Cosine (Zero Target Coordinates)}} & \multicolumn{1}{c}{\textsc{CSLS}} \\
\cmidrule(lr){2-8}\cmidrule(lr){9-9}
\textsc{Route} & \textsc{Global-SO} & $\mathrm{I0T}_{\mathrm{post}}$ & \textsc{Whit.\ CCA} & \textsc{DB-MLP} & \textsc{Loc.\ Affine} & \textsc{Latent-SO} & \textbf{\textsc{Latent-PG}} & \textsc{PG+CSLS} \\
\midrule
Campus $3$D $\to$ DINOv3-L & 74.7 & 78.5 & 88.6 & 99.1 & \textbf{99.6} & 96.5 & \underline{99.4} & 99.8 \\
Campus DINOv3-L $\to$ $3$D & 55.8 & 58.7 & 73.6 & 84.9 & \textbf{86.4} & 79.0 & \underline{85.2} & 86.7 \\
Campus $3$D $\to$ SigLIP2 & 68.0 & 72.9 & 85.7 & 98.1 & \textbf{99.4} & 97.1 & \textbf{99.4} & 99.4 \\
Campus SigLIP2 $\to$ $3$D & 46.9 & 51.7 & 61.8 & 68.5 & \underline{74.6} & 70.2 & \textbf{77.6} & 77.3 \\
Campus Event $\to$ DINOv3-L & 66.8 & 69.7 & 77.0 & 73.8 & \underline{78.4} & 78.2 & \textbf{80.4} & 82.0 \\
Campus SC-FFT $\to$ DINOv3-L & 61.3 & 63.7 & 88.4 & \textbf{99.9} & \textbf{99.9} & 95.7 & 99.6 & 99.9 \\
\textbf{KITTI-360} (DN2-L$\to$DN3-L) & 92.5 & 93.7 & 98.0 & 99.9 & \textbf{100.0} & 99.3 & \textbf{100.0} & 100.0 \\
Night $3$D $\to$ Day VPR & 89.7 & 90.5 & 91.8 & 96.3 & \textbf{96.9} & 94.5 & \underline{96.6} & 96.6 \\
Night VPR $\to$ Day $3$D & 30.2 & 28.9 & 34.0 & 45.4 & \textbf{50.3} & 44.9 & \underline{46.3} & 41.5$^\dagger$ \\
Night VPR $\to$ Day CosPlace & 47.2 & 45.6 & 45.4 & 51.1 & \underline{51.6} & 51.3 & \textbf{51.9} & 43.9$^\dagger$ \\
\midrule
\textbf{10-Route Mean R@1 (\%)} & 63.3 & 65.4 & 74.4 & 81.7 & \textbf{83.7} & 80.7 & \underline{83.6} & 82.7 \\
\textbf{Chart Conditioning ($\mathrm{cond}$)} & 1.0 & 1.0 & -- & -- & 199--3{,}191 & 1.0 & \textbf{3.1--7.2} & 3.1--7.2 \\
\bottomrule
\end{tabular*}

\vspace{2.5pt}
\begin{tabular*}{\textwidth}{@{\extracolsep{\fill}}lcccc@{}}
\toprule
\multicolumn{5}{@{}l}{\emph{(b) Zero-pair Canonical-Hub forward retrieval vs.\ native-space round-trip inversion ($\boldsymbol{T}_b^{-\top}\boldsymbol{T}_a^\top$, DINOv3-L hub mean)}} \\
\textsc{Atlas Parameterization ($\gamma$)} & \textsc{Forward Hub R@1 (\%)}$\uparrow$ & \textsc{Round-Trip Inverse R@1 (\%)}$\uparrow$ & \textsc{Mean $\mathrm{cond}$}$\downarrow$ & \textsc{Inv.\ Amp.}$\downarrow$ \\
\midrule
\textsc{Latent-SO} ($\boldsymbol{R}_m$, unwhitened rotation) & 93.6 & 89.8 & \textbf{1.0} & \textbf{1.00$\times$} \\
Ridge-Whitened Polar ($\gamma{=}0^+$, $\Polar(\boldsymbol{W}_m)$) & 95.4 & \underline{94.7} & \textbf{1.0} & \textbf{1.00$\times$} \\
\textbf{\textsc{Latent-PG} ($\gamma{=}0.5$, polar midpoint)} & \textbf{97.4} & \textbf{96.1} & \underline{5.4} & \underline{1.47$\times$} \\
Orthogonal-Prior Affine ($\gamma{=}1.0$, $\boldsymbol{W}_m$) & \underline{96.0} & 93.8 & 31.4 & 2.76$\times$ \\
Zero-Prior Local Affine ($\boldsymbol{W}_m^{(0)}$) & 95.7 & 33.5 & 2{,}206 & 50.2$\times$ \\
\bottomrule
\end{tabular*}

\vspace{2.5pt}
\setlength{\tabcolsep}{1.0pt}
\begin{tabular*}{\textwidth}{@{\extracolsep{\fill}}lccccccc@{}}
\toprule
\multicolumn{8}{@{}l}{\emph{(c) $2$D city-scale public street-view localization ($K{=}256$, $0\%$ coords, $0\%$ off-route calibration labels;} \textsc{Z-Gate}\emph{: Eq.~\eqref{eq:sharpness_weight} $z{\ge}3.5$)}} \\
& \multicolumn{6}{c}{\textsc{All Queries ($100\%$ Coverage)}} & \textsc{Gated} \\
\cmidrule(lr){2-7}\cmidrule(lr){8-8}
\textsc{2D City Grid / Metric} & \textsc{Global-SO} & \textsc{Whit.\ CCA} & \textsc{DB-MLP} & \textsc{Loc.\ Affine} & \textsc{Latent-SO} & \textbf{\textsc{Latent-PG}} & \textsc{PG + Z-Gate} \\
\midrule
\textbf{Seoul} ($1{,}847$ nodes): $<25\,\mathrm{m}\uparrow$ / Mean $\mathrm{m}\downarrow$ & 54.6/170.1 & 80.8/66.8 & \underline{83.9}/64.4 & 83.2/76.3 & 81.1/\underline{62.8} & \textbf{85.0/51.2} & 94.3/16.2 ($75.8\%$) \\
\textbf{Seoul} Off-Route Out.\ (\%)$\downarrow$ / $\mathrm{cond}$ & 20.8/1.0 & 4.5/-- & 2.9/-- & 6.9/$23.5\mathrm{k}$ & \textbf{0.9}/1.0 & \underline{1.3}/8.2 & 0.1 ($1{,}780/2{,}348$) \\
\textbf{Toronto} ($2{,}918$ nodes): $<25\,\mathrm{m}\uparrow$ / Mean $\mathrm{m}\downarrow$ & 44.1/358.5 & \underline{70.1}/177.4 & 67.9/\underline{167.4} & 62.9/282.4 & 62.8/209.6 & \textbf{75.1/138.6} & 78.8/101.7 ($70.3\%$) \\
\textbf{Toronto} Off-Route Out.\ (\%)$\downarrow$ / $\mathrm{cond}$ & 20.5/1.0 & 8.0/-- & 4.6/-- & 18.6/$598\mathrm{k}$ & \underline{4.2}/1.0 & \textbf{2.3}/4.4 & 1.1 ($1{,}231/1{,}750$) \\
\bottomrule
\addlinespace[2pt]
\multicolumn{8}{@{}p{0.98\textwidth}@{}}{\scriptsize $^\dagger$Inductive CSLS degrades nighttime shifts (raw cosine stays default). At $N{=}67{<}K{=}128$, \textsc{Latent-PG} holds $\mathrm{cond}{=}3.7$ ($46.5\%$) vs.\ $\infty$ (\textsc{Loc.\ Affine}). Means/ratios pre-date $0.1\text{ pp}$ rounding. Full city $K{=}128/256$, KITTI~\texttt{0005}, CIs, and query-MLP appear in Fig.~S2, Tables~S9d--e.}
\end{tabular*}
\end{table*}

\para{Shrinkage Stability and Route-Level Parity.}
Orthogonal shrinkage prevents rank collapse across narrow bandwidths and scarce samples (Table~\ref{tab:ablation_cca_so}a, Table~S8). On ViViD and KITTI-360 ($\lambda_d{=}0.05$), shrinking toward $\boldsymbol{R}_{\mathrm{global}}$ lifts $\sigma_K/\sigma_1$ by $10^1\text{--}10^5{\times}$ from $10^{-10}$ ($c_\sigma{\in}\{0.25, 0.50\}$, $N_{\mathrm{eff}}{=}11\text{--}194$, DINOv3-L$\to$$3$D), retaining $96.3\%\text{--}96.5\%$ (Campus) and $99.3\%$ (KITTI) recall, $\det(\boldsymbol{W}_m){>}0$ across all $6{,}400$ charts ($\min\sigma_K{=}0.047$), and $\mathrm{cond}{=}3.7$ ($46.5\%$) at $N{=}67{<}K{=}128$ (vs.\ $\infty$, Local Affine). At $c_\sigma{=}0.50$, \textsc{Latent-PG} surpasses \textsc{Latent-SO} ($+6.2\text{--}7.4\text{ pp}$ narrowing RGB$\to$$3$D aliasing), $\mathrm{I0T}_{\mathrm{post}}$, Whitened CCA, and query ResMLP (Table~S9d) on all $10$ routes, leads \textsc{DB-MLP} on $9/10$ ($83.6\%$ vs.\ $81.7\%$), and matches Local Affine ($83.6\%$ vs.\ $83.7\%$) at $55\text{--}569{\times}$ lower $\mathrm{cond}$ ($3.1\text{--}7.2$). Inductive CSLS aids $4/7$ day routes yet degrades night tracks ($46.3\%{\to}41.5\%$, $51.9\%{\to}43.9\%$), leaving~\eqref{eq:prerot_identity} default.

\para{Canonical-Hub Round-Trip Inversion.}
Forward accuracy conceals null-space contraction under bidirectional synthesis (Table~\ref{tab:ablation_cca_so}b). Zero-prior Local Affine reaches $95.7\%$ forward yet drops to $33.5\%$ round-trip inverse ($\mathrm{cond}{=}2{,}206$, $50.2{\times}$ amplification). Preserving unseen directions, \textsc{Latent-PG} leads forward ($97.4\%$) and inverse recall ($96.1\%$, $\mathrm{cond}{=}5.4$, $1.47{\times}$), whereas $\gamma{=}0^+$ degrades night OOD ($37.2\%$, Table~S8d) and \textsc{Latent-SO} yields $89.8\%$ ($\mathrm{cond}{=}1$).

\para{Off-Route Outlier Suppression on 2D City Grids.}
City grids expose unregularized maps (Table~\ref{tab:ablation_cca_so}c, Fig.~S2, Table~S9e): across $1{,}302\text{--}2{,}278$ off-route nodes, $\ker(\boldsymbol{G}_m)$ inflates Local Affine $\mathrm{cond}$ to $23.5\mathrm{k}/598\mathrm{k}$ ($6.9\%/18.6\%$ outliers). At $\mathrm{cond}{=}4.4\text{--}8.2$, \textsc{Latent-PG} cuts outliers $5.4\text{--}8.2{\times}$ ($1.3\%/2.3\%$) and leads at $85.0\%/75.1\%$ ($+12.2\text{ pp}$ vs.\ Local Affine, $+5.0\text{ pp}$ vs.\ Whitened CCA on Toronto), gating~\eqref{eq:sharpness_weight} ($z{\ge}3.5$) reaches $0.1\%$ ($94.3\%$, $1{,}780/2{,}348$) and $1.1\%$ ($78.8\%$, $1{,}231/1{,}750$), and KITTI~\texttt{0005} ($\gamma{=}0.25$, $3$-scan $m{>}0.04$) avoids $68.0\%$ ICP errors ($0/364$ false positives).

\para{Empirical Takeaways.}
Across analytic manifolds, $11$ FMs, ScanNet++, $156$ multi-sensor pairs, and $2$D grids, $2$-slice relative coherence scales as $|\Delta\kappa|^{-1/2}$, while local charts reach $98.6\%$ Campus, $99.1\%$ HeLiPR, $97.4\%/96.1\%$ forward/inverse hub recall, and $0.1\%/1.1\%$ gated city outliers.

\FloatBarrier
\section{Conclusion}
\label{sec:conclusion}

Frozen vision, $3$D, event, and geometric encoders share semantics over continuous manifolds, yet global alignment fails for two reasons. Scalar curvature mismatch precludes smooth global state-preserving isometry, while $2$-slice $\Delta\kappa{\neq}0$ bounds relative-holonomy radius by $|\Delta\kappa|^{-1/2}$, isolated via Relative Polar Holonomy. Physical observation null-spaces collapse states before encoding, imposing an irreducible floor.

Within these bounds, we built a coordinate-free spherical atlas pairing Voronoi rotations (\textsc{Latent-SO}) with the polar midpoint (\textsc{Latent-PG}), absorbing anisotropy at low conditioning with single-dot-product lookup. Layer selection, conformal sizing, Sinkhorn-EM bootstrapping, and hub fusion address curved layers, budgets, unpaired scenes, and multi-sensor inputs across analytic manifolds, $11$ FMs, ScanNet++, outdoor routes, and $2$D grids.

Three boundaries remain open: paired charts require bootstrapping or online updates on unseen scenes, static maps cannot recover signal lost in physical null-spaces without active sensing or fusion, and our charts assume smooth manifolds rather than discrete graphs or $1$D sequences.

\section*{Acknowledgment}
During preparation, the author used Google Gemini~\cite{google2026gemini} for language editing, plotting, and scripting (Section~\ref{sec:experiments}). All proofs, designs, empirical checks, and manuscript content remain the author's sole responsibility.

\bibliographystyle{IEEEtran}
\bibliography{references}

\end{document}